\documentclass[12pt]{article}

\usepackage[margin=1in]{geometry}

\usepackage{setspace}

\usepackage{graphicx}

\usepackage{enumitem}

\usepackage{microtype}
\usepackage{subfigure}
\usepackage{booktabs}
\usepackage{comment}
\usepackage{wrapfig}
\usepackage{arydshln}
\usepackage{enumitem}
\usepackage{multirow}
\usepackage{url}
\usepackage{natbib}
\usepackage{authblk}

\RequirePackage[colorlinks,citecolor=blue,linkcolor=blue,urlcolor=blue,pagebackref]{hyperref}

\usepackage{amsmath}
\usepackage{amssymb}
\usepackage{mathtools}
\usepackage{amsfonts}
\usepackage{bm}
\usepackage{bbm}

\usepackage{algorithm}
\usepackage{algorithmic}

\def\1{\bm{1}}

\def\bmdelta{{\bm{\delta}}}

\DeclareMathAlphabet{\mathsfit}{\encodingdefault}{\sfdefault}{m}{sl}
\SetMathAlphabet{\mathsfit}{bold}{\encodingdefault}{\sfdefault}{bx}{n}

\def\calA{{\mathcal{A}}}
\def\calB{{\mathcal{B}}}

\def\calE{{\mathcal{E}}}
\def\calF{{\mathcal{F}}}

\def\calH{{\mathcal{H}}}

\def\calR{{\mathcal{R}}}
\def\calS{{\mathcal{S}}}

\newcommand{\E}{\mathbb{E}}

\newcommand{\KL}{D_{\mathrm{KL}}}

\newcommand{\p}[1]{\left(#1\right)}
\newcommand{\sqb}[1]{\left[#1\right]}
\newcommand{\cb}[1]{\left\{#1\right\}}

\newcommand{\norm}[1]{\left\|#1\right\|}

\newcommand{\Exp}[1]{\mathbb{E}\left[#1\right]}

\usepackage{amsthm}

\theoremstyle{plain}

\newtheorem{theorem}{Theorem}[section]
\newtheorem{lemma}[theorem]{Lemma}

\newtheorem{corollary}[theorem]{Corollary}
\newtheorem{proposition}[theorem]{Proposition}

\newtheorem{definition}{Definition}[section]

\usepackage[textsize=tiny]{todonotes}
\usepackage{multirow}
\usepackage{wrapfig}
\usepackage{subfigure}
\usepackage{tabularx}

\usepackage{xcolor}
\newcount\Comments  
\newcommand{\kibitz}[2]{\ifnum\Comments=1\textcolor{#1}{#2}\fi}

\usepackage{listings}

\usepackage{tabularx}

\usepackage[capitalize,noabbrev]{cleveref}

\allowdisplaybreaks

\title{Regret Lower Bounds for Best-of-Both-Worlds Bandits\texorpdfstring{\\}{ }under Self-Bounding Constraints}

\author[1]{Masahiro Kato\thanks{Email: \texttt{mkato-csecon@g.ecc.u-tokyo.ac.jp}}$\,$}
\author[2]{Kei Nakagawa}

\affil[1]{Mizuho-DL Financial Technology, Will Inc., NP-hard Inc., Osaka Metropolitan University}
\affil[2]{Osaka Metropolitan University}

\date{\today}

\begin{document}

\maketitle

\begin{abstract}
We study regret lower bounds for best-of-both-worlds bandits under a self-bounding constraint. For $K$ arms and $T$ rounds, the constraint requires regret to be at least the gap parameter $\Delta$ times the expected number of selections of arms other than a fixed arm $i^*$ minus the corruption level $C$. When losses may depend on past actions, we prove a minimax lower bound of order $\sqrt{CS\log(T\Delta/C)}$ over all policies for an intermediate range of $C$, where $S=(K-1)/\Delta$. Our bound matches the leading term of the upper bound of \citet{Masoudian2021} for Tsallis-INF up to a constant factor and improves on the $\sqrt{CK/\Delta}$ term in the lower bound of \citet{Ito2021onoptimal} by a factor of order $\sqrt{\log(T\Delta/C)}$. When losses are determined before the first round, the term depending on $C$ in the minimax regret is of order $\sqrt{CS}$ for fixed $K$ and $\Delta$. For arm-dependent gap parameters, our lower bound for adaptive losses holds with $S=\sum_{i\ne i^*}1/\Delta_i$ and the harmonic mean of the positive gap parameters in place of $\Delta$ in the logarithm. We also obtain lower bounds of order $\sqrt{dCS\log(T\Delta/C)}$ for bandits with $d$ contexts and $(C^2\Delta^{-2}\log(T\Delta/C))^{1/3}$ for a partial monitoring game.
\end{abstract}

\section{Introduction}
\label{sec:intro}

This study investigates regret lower bounds for the multi-armed bandit problem in the adversarial regime with a self-bounding constraint. This regime, introduced by \citet{Zimmert2021tsallisinf}, lies between the stochastic regime and the adversarial regime, in both of which best-of-both-worlds algorithms perform nearly optimally \citep{Bubeck2012bestof,Zimmert2021tsallisinf}. The constraint depends on a gap parameter $\Delta>0$ and a corruption level $C\ge0$.

In this regime, the existing upper and lower bounds on regret differ by a logarithmic factor. For $K$-armed bandits with $T$ rounds, \citet{Zimmert2021tsallisinf} show that the regret of Tsallis-INF has a term of order $\sqrt{C(K-1)\log T/\Delta}$. For an intermediate range of $C$, the refined analysis of \citet{Masoudian2021} gives the leading term
\begin{equation}
D_T(C,\Delta,K)
=\sqrt{\frac{C(K-1)}{\Delta}\log\p{\frac{T\Delta}{C}}},
\label{eq:target-rate}
\end{equation}
where the factor $\log(T\Delta/C)$ can be much smaller than $\log T$ when $C$ is large. In contrast, the lower bound of \citet[Theorem~6]{Ito2021onoptimal}, which holds for any algorithm, has a term of order $\sqrt{CK/\Delta}$ without a logarithmic factor.

Whether this logarithmic factor is necessary has remained an open problem. \citet{Ito2021onoptimal} conjectures that the lower bound can be improved under assumptions on consistent policies \citep{Lai1985asymptoticallyefficient} and that the upper bound of \citet{Zimmert2021tsallisinf} is tight up to a constant factor. Similarly, \citet[Chapter~6]{Masoudian2023thesis} conjectures that the upper bound \eqref{eq:target-rate} has a matching lower bound.

This study addresses this open problem by proving a minimax lower bound of order $D_T(C,\Delta,K)$ over all policies. For each arm, we construct a conditional law of the losses given the past that satisfies the self-bounding constraint and under which this arm is optimal. For every policy, the regret under at least one of these $K$ conditional laws is at least a constant times \eqref{eq:target-rate}.

\subsection{Setup}
\label{sec:setting}

We consider $K\ge2$ arms and $T$ rounds. In round $t$, the decision-maker selects an arm $I_t\in\{1,\ldots,K\}$ and observes only its loss $Y_t=\ell_{t,I_t}$, where $\ell_t\in[0,1]^K$. A policy $\pi$ specifies a distribution over arms given the observed history $H_{t-1}=((I_s,Y_s))_{s<t}$. It may depend on $K$ and $T$ and may retain past private random draws.

A nonanticipating environment $\calE$ draws $\ell_t$ conditionally on the past actions, past loss vectors, and its own past random draws, independently of the decision-maker's current randomization. We call losses adaptive when they may depend on past actions. An arm minimizing the mean loss given the observed history and the decision-maker's past random draws is conditionally optimal. The conditional gap of arm $i$ relative to arm $j$ is the mean of $\ell_{t,i}-\ell_{t,j}$ given the same information.

We evaluate a policy by its pseudo-regret
\begin{equation}
\begin{aligned}
R_T(\pi,\calE)
={}&\E_{\pi,\calE}\sqb{\sum_{t=1}^T\ell_{t,I_t}}\\
&-\min_{i\in\{1,\ldots,K\}}
\E_{\pi,\calE}\sqb{\sum_{t=1}^T\ell_{t,i}},
\end{aligned}
\label{eq:regret}
\end{equation}
where both expectations refer to the history generated by $\pi$ in $\calE$ \citep{Zimmert2021tsallisinf}. We call any arm attaining the minimum a best fixed arm. We write regret for pseudo-regret and $R_t$ for the same expression through round $t$. Let $N_i(t)=\sum_{s=1}^t\mathbbm{1}\sqb{I_s=i}$, where $\mathbbm{1}\sqb{\cdot}$ denotes the indicator.

\begin{definition}[Adversarial regime with a self-bounding constraint]
\label{def:sb}
For $\Delta>0$ and $C\ge0$, we say that a nonanticipating environment $\calE$ is in the adversarial regime with a $(\Delta,C,T)$ self-bounding constraint if there is a fixed arm $i^*$ such that, for every policy $\pi$, we have
\begin{equation}
R_T(\pi,\calE)\ge
\Delta\E_{\pi,\calE}[T-N_{i^*}(T)]-C.
\label{eq:sb}
\end{equation}
Let $\calS_{K,T}(\Delta,C)$ denote the class of these environments.
\end{definition}

We call $\Delta$ the gap parameter and $C$ the corruption level \citep{Zimmert2021tsallisinf,Ito2021onoptimal}. The smallest corruption level of an environment is the smallest $C$ for which it belongs to $\calS_{K,T}(\Delta,C)$, and likewise for the classes defined below. The decision-maker does not know $i^*$, and \eqref{eq:sb} is imposed only at $T$.

In the stochastic regime, the loss vectors are independent and identically distributed across rounds. If every other arm has mean loss at least $\Delta$ above that of $i^*$, then \eqref{eq:sb} holds with $C=0$. If each of these vectors is drawn independently of the past interaction and then corrupted by an adversary, \eqref{eq:sb} holds when, under every policy, $C$ is at least twice the expected total amount of corruption, where the total amount of corruption is the sum over rounds of the maximum absolute change in any arm's loss \citep[Section 5.1]{Zimmert2021tsallisinf}.

The minimax regret over all policies is
\begin{equation}
\calR(K,T,\Delta,C)
=\inf_{\pi}
\sup_{\calE\in\calS_{K,T}(\Delta,C)}R_T(\pi,\calE).
\label{eq:minimax}
\end{equation}

For arm-dependent gap parameters, let $\bm{\Delta}=(0,\Delta_2,\ldots,\Delta_K)$ with $0<\Delta_j\le1/4$ for $j>1$. An environment belongs to $\calS_{K,T}(\bm{\Delta},C)$ if there is a permutation $\tau$ such that $R_T\ge\E[\sum_{t=1}^T\Delta_{\tau(I_t)}]-C$ holds for every policy. For a fixed assignment, we write $\Delta_i$ for the gap parameter $\Delta_{\tau(i)}$ of arm $i$ and $i^*$ for the arm assigned zero. The decision-maker does not know the assignment. We write $\calR(K,T,\bm{\Delta},C)$ for \eqref{eq:minimax} with this environment class.

All logarithms are natural. We write $\KL(P,Q)$ for the relative entropy of $P$ with respect to $Q$ and $\operatorname{kl}(p,q)=\KL(\operatorname{Ber}(p),\operatorname{Ber}(q))$ for its Bernoulli counterpart.

\subsection{Contributions}
\label{sec:main}

For intermediate corruption levels $C$, we obtain the following lower bounds, where for equal gap parameters, we define $S=(K-1)/\Delta$:
\begin{itemize}[nosep,leftmargin=*]
\item Multi-armed bandits: a minimax lower bound of order $\sqrt{CS\log(T\Delta/C)}$ over all policies, matching the leading term of the upper bound for Tsallis-INF (Theorem~\ref{thm:unrestricted}).
\item Contextual bandits with $d$ contexts: a minimax lower bound of order $\sqrt{dCS\log(T\Delta/C)}$ over all policies (Theorem~\ref{thm:contextual}).
\item Partial monitoring: a minimax lower bound of order $(C^2\Delta^{-2}\log(T\Delta/C))^{1/3}$ over all policies in a three-action game (Theorem~\ref{thm:pm}).
\end{itemize}

\paragraph{Lower bounds for multi-armed bandits.}
For arm-dependent gap parameters, define $S=\sum_{i\ne i^*}1/\Delta_i$, $\Delta_{\min}=\min_{i\ne i^*}\Delta_i$, and $\bar\Delta=(K-1)/S$, the harmonic mean of the positive gap parameters. For $C>0$, let $h=\log(T\bar\Delta/C)$.

\begin{theorem}[Minimax lower bound for all policies]
\label{thm:unrestricted}
Suppose $C\ge Sh/64$ and $h\ge15+2\log(\bar\Delta/\Delta_{\min})$ hold. There exists a set $\mathcal F\subseteq\calS_{K,T}(\bm{\Delta},C)$ of $K$ environments such that
\begin{equation}
\begin{aligned}
\calR(K,T,\bm{\Delta},C)
&\ge\inf_\pi\max_{\calE\in\mathcal F} R_T(\pi,\calE)\\
&\ge\frac{1}{384}\sqrt{CSh}.
\end{aligned}
\label{eq:unrestricted}
\end{equation}
For each arm, $\mathcal F$ contains an environment in which this arm is conditionally optimal in every round.
\end{theorem}

For equal gap parameters, the lower bound in \eqref{eq:unrestricted} is $D_T(C,\Delta,K)/384$. The set $\mathcal F$ does not depend on the policy, but the environment attaining the maximum may. The proof in Section~\ref{sec:unrestricted} allows the decision-maker to know the gap parameters and $C$.

Corollary~\ref{cor:matching} gives a condition under which Tsallis-INF attains an upper bound of the same order. For fixed $K$ and gap parameters, Corollary~\ref{cor:all-slack} determines the minimax rate uniformly over $C\ge0$. For equal gap parameters, the logarithm in this rate has order $\log T$ for $C=T^\alpha$ with $0<\alpha<1$, as suggested by \citet{Ito2021onoptimal}, but equals $\log\log T$ for $C=\Delta T/\log T$ (Corollary~\ref{cor:poly}).

For oblivious losses, which are drawn before the first round, the term depending on $C$ in the minimax regret is of order $\sqrt{CS}$ for fixed $K$ and gap parameters (Theorem~\ref{thm:oblivious-rate}). At $C=\sqrt T$, for example, the rate is of order $T^{1/4}$ for oblivious losses and $T^{1/4}\sqrt{\log T}$ when losses may depend on past actions. The same rates hold for environments in which one arm is conditionally optimal in every round (Corollary~\ref{cor:conditional-best}).

\paragraph{Origin of the logarithm.}
We construct an environment $\calE_0$ in which arm~$1$ is optimal and the gaps stay small until the sum of the gap parameters of the selected arms reaches $C/2$. In contrast, \citet[Appendix~A.4]{Ito2021onoptimal} reduces the gaps for a fixed number of rounds. That period can end before the decision-maker has selected any suboptimal arm.

Until this sum reaches $C/2$, the environment $\calE_0$ has the same law as an environment in the stochastic regime with small gaps. We compare this law with the one obtained by changing only the mean loss of an arm $j\ne1$ so that arm $j$ becomes optimal. We choose the small gaps so that the regret on $\calE_0$ is at least a constant times $\sqrt{CSh}$ if the sum reaches $C/2$ with probability at least $1/8$. Otherwise, for some $j$, the relative entropy between the two laws until the sum reaches $C/2$ is at most $h/16$. Under the law with small gaps, with probability greater than $1/8$, the decision-maker then selects arm~$1$ in more than half of the rounds, and the likelihood ratio of the other law to this law stays between $e^{-h/2}$ and $2$. The alternative environment for arm $j$ uses this likelihood ratio to decide when to set its gaps equal to the gap parameters, so that the self-bounding constraint holds. Since $T\Delta_{\min}e^{-h/2}\ge C$ holds, the regret on this alternative is also at least a constant times $\sqrt{CSh}$ (Section~\ref{sec:unrestricted}).

\paragraph{Contextual bandits.}
The lower bound in Theorem~\ref{thm:contextual} holds both when each context occurs equally often in a deterministic sequence and when contexts are drawn independently and uniformly. Running Tsallis-INF separately in each context matches this bound under the conditions in Appendix~\ref{app:ctx-matching}.

\paragraph{Partial monitoring.}
In our three-action game, only the third action reveals the loss difference between the two potentially optimal actions. In the environments used for the lower bound, each selection of the third action incurs regret at least $1/2$, even when the gap between the other two actions is small. The regret incurred by these selections gives the exponent $2/3$ on $C$ in Theorem~\ref{thm:pm}. For fixed $\Delta$, we combine this theorem with the upper bound for bandits with graph feedback in \citet[Corollary~11]{Tsuchiya2024asimple} to determine the minimax rate uniformly over $C\ge0$ (Corollary~\ref{cor:pm-all-slack}).

\subsection{Related Work}
\label{sec:related}

In the stochastic regime, the logarithmic lower bound of \citet{Lai1985asymptoticallyefficient} is derived for policies whose regret on each fixed environment is $o(T^\gamma)$ for every $\gamma>0$. Such policies are called consistent \citep[Definition~16.1]{lattimore2020bandit}. The conjecture of \citet{Ito2021onoptimal} concerns consistent policies, whereas Theorem~\ref{thm:unrestricted} holds for all policies.

\citet[Theorem~1]{Anonymous2026logarithmfree} obtain a $\sqrt{CS}$ term for Tsallis-INF under a bound on $\E\sum_t\max_i\{\Delta_i-g_{t,i}\}$, where $g_{t,i}$ is the mean of $\ell_{t,i}-\ell_{t,i^*}$ given the past. They leave open in Section~6 whether the logarithm can also be removed when only \eqref{eq:sb} is imposed. Our lower bound for adaptive losses rules this out for all policies (Theorem~\ref{thm:unrestricted}). For oblivious losses with fixed $K$ and gap parameters, we obtain the $\sqrt{CS}$ term by randomly replacing observed losses by zero in the updates of Tsallis-INF with reduced-variance estimators (Theorem~\ref{thm:oblivious-rate}).

For problems other than multi-armed bandits, \citet{Dann2023ablackbox} use reductions to obtain best-of-both-worlds guarantees for contextual bandits and bandits with graph feedback. For partial monitoring, \citet{Tsuchiya2023bestof} give algorithms under self-bounding constraints, and \citet{Tsuchiya2024explorationby} obtain logarithmic regret in the stochastic regime. For weakly observable graphs, \citet[Theorem~5]{Ito2022nearlyoptimal} give an upper bound under a self-bounding constraint whose term depending on $C$ is of order $(C^2\Delta^{-2}\log^2T)^{1/3}$ for a fixed graph. \citet{Tsuchiya2024asimple} refine the dependence on $C$ for globally observable games and weakly observable graphs, and Theorem~\ref{thm:pm} gives a lower bound with the same dependence on $C$ for our game.

\section{Construction and Proof}
\label{sec:proof}

We first construct $\calE_0$ for equal gap parameters and compare it with alternative environments in the stochastic regime up to a stopping time. These alternatives can violate the self-bounding constraint. Section~\ref{sec:unrestricted} extends the construction to arm-dependent gap parameters and uses likelihood ratios to define alternatives that satisfy the constraint, which proves Theorem~\ref{thm:unrestricted}. Section~\ref{sec:testing} shows that $\calE_0$ alone gives a lower bound for policies whose regret in the stochastic regime is at most of order $\sqrt{KT}$.

\subsection{Construction of the Environment \texorpdfstring{$\calE_0$}{E0}}
\label{sec:construction}

Let $M_t$ denote the number of selections of arms other than arm~$1$ through round $t$, so that
\begin{equation}
M_t=\sum_{s=1}^t\mathbbm{1}\sqb{I_s\ne1},\qquad M_0=0.
\label{eq:count}
\end{equation}
Fix $0<\varepsilon\le\Delta\le1/4$. For each integer $s\ge0$, define
\begin{equation}
\begin{aligned}
u(s)&=\min\{C,(\Delta-\varepsilon)s\},\\
g(s)&=\Delta-u(s+1)+u(s).
\end{aligned}
\label{eq:potential}
\end{equation}
The environment $\calE_0$ draws independent Bernoulli losses conditional on the past, with
\begin{equation}
\E[\ell_{t,i}\mid H_{t-1}]=\tfrac12+\mathbbm{1}\sqb{i\ne1}g(M_{t-1}).
\label{eq:environment}
\end{equation}
As a function of $s$, the gap $g(s)$ equals $\varepsilon$ while $(s+1)(\Delta-\varepsilon)\le C$ holds, takes at most one value strictly between $\varepsilon$ and $\Delta$, and equals $\Delta$ once $s(\Delta-\varepsilon)\ge C$ holds.

\begin{lemma}[Regret on $\calE_0$]
\label{lem:identity}
For every policy $\pi$ and every $1\le t\le T$, we have
\begin{equation}
\begin{aligned}
R_t(\pi,\calE_0)
&=\Delta\E[M_t]-\E[u(M_t)]\\
&=\E[\max\{\varepsilon M_t,\Delta M_t-C\}].
\end{aligned}
\label{eq:identity}
\end{equation}
Consequently, $\calE_0\in\calS_{K,T}(\Delta,C)$ holds. If $C\le(\Delta-\varepsilon)T$ holds, then the smallest corruption level of $\calE_0$ is $C$.
\end{lemma}

This identity follows by summing the conditional gaps over the $M_t$ selections of arms $i\ne1$, since the increments of $u$ telescope. Always selecting arm $2$ gives $u(M_T)=C$ if $C\le(\Delta-\varepsilon)T$ holds (Appendix~\ref{app:proof-identity}).

\subsection{Alternative Environments and a Stopping Time}
\label{sec:alternatives}

Choose an integer $1\le n<T$ satisfying
\begin{equation}
n(\Delta-\varepsilon)\le C.
\label{eq:prefix-condition}
\end{equation}
For $j\ne1$, the alternative environment $\calE_j$ is in the stochastic regime and has independent Bernoulli losses with means
\begin{equation}
\mu_i^{(j)}=
\tfrac12+\varepsilon\mathbbm{1}\sqb{i\ne1}-2\varepsilon\mathbbm{1}\sqb{i=j}.
\label{eq:alternative}
\end{equation}
Let $P$ and $Q_j$ denote the laws of the observed history under the same policy in $\calE_0$ and $\calE_j$, respectively. We compare these laws up to the round of the $n$th selection of an arm other than arm~$1$, or up to round $T$ if there are fewer than $n$ such selections. This stopping time is
\begin{equation}
\sigma=\min\{T,\inf\{t\ge1:M_t=n\}\}.
\label{eq:stopping}
\end{equation}
With $\inf\varnothing=+\infty$, the event
\begin{equation}
A=\{M_\sigma<n\}=\{M_T<n\}
\label{eq:event}
\end{equation}
is determined by the history through round $\sigma$. By \eqref{eq:prefix-condition}, the first $n$ selections of arms other than $1$ under $P$ have gap $\varepsilon$.

Let $H_\sigma=((I_t,Y_t))_{t=1}^{\sigma}$ record the actions and observed losses through round $\sigma$, and denote its distributions under $P$ and $Q_j$ by $P_\sigma$ and $Q_{j,\sigma}$, respectively. The relative entropy between these distributions involves $d_\varepsilon=\operatorname{kl}(1/2+\varepsilon,1/2-\varepsilon)$.

\begin{lemma}[Relative entropy at the stopping time]
\label{lem:kl}
Under \eqref{eq:prefix-condition}, we have
\begin{equation}
\KL(P_\sigma,Q_{j,\sigma})
=d_\varepsilon\E_P[N_j(\sigma)].
\label{eq:kl}
\end{equation}
We also have
\begin{equation}
d_\varepsilon=2\varepsilon\log\p{\frac{1+2\varepsilon}{1-2\varepsilon}}\le16\varepsilon^2.
\label{eq:d}
\end{equation}
\end{lemma}

Through round $\sigma$, the policy assigns the same action probabilities under both laws at any common history, and only the mean loss of arm $j$ differs. Hence only observations of arm $j$ contribute to the log likelihood ratio \citep{Kaufmann2016complexity}, each with conditional expectation $d_\varepsilon$ under $P$ (Appendix~\ref{app:likelihood}).

\subsection{A Lower Bound for All Policies}
\label{sec:unrestricted}

For arm-dependent gap parameters, we assign $\Delta_1=0$ and replace $M_t$ by $W_t=\sum_{s=1}^t\Delta_{I_s}$. For a constant $\theta\in(0,1/2]$, let $u(w)=\min\{C,(1-\theta)w\}$. Given the past, $\calE_0$ draws independent Bernoulli losses with conditional means $1/2+g_i(W_{t-1})$, where $g_i(w)=\Delta_i-u(w+\Delta_i)+u(w)$. As in Lemma~\ref{lem:identity}, summing the conditional gaps gives $R_T(\pi,\calE_0)=\E[W_T-u(W_T)]$. If $\max_i\Delta_i\le C/2$ holds, each arm $i\ne1$ has gap $\theta\Delta_i$ in every round with $W_{t-1}<C/2$ (Appendix~\ref{app:unequal}).

To define the alternative environment for each $j>1$, we use the likelihood ratio of the observed history to decide when to set the conditional gaps equal to the gap parameters.

\begin{proof}[Proof of Theorem~\ref{thm:unrestricted}]
Let $r=\bar\Delta/\Delta_{\min}$, $\Delta_{\max}=\max_{i>1}\Delta_i$, $\Delta_1=0$, and $\theta=\sqrt{Sh/C}/16$. We have $\theta\le1/2$ and
\begin{equation}
\begin{aligned}
C&\ge Sh/64\ge15/16\ge3\Delta_{\max},\\
T\Delta_{\min}e^{-h/2}&=Ce^{h/2}/r\ge C.
\end{aligned}
\label{eq:unrestricted-size}
\end{equation}
In Appendix~\ref{app:unequal}, the identity \eqref{eq:unequal-identity} and the conditional means of $\calE_0$ up to the first time $W_t\ge C/2$ require only $\theta\le1/2$ and $\Delta_{\max}\le C/2$.

\paragraph{Two laws in the stochastic regime.}
For the moment, consider independent Bernoulli losses with means $\mu_i=1/2+\theta\Delta_i$. For an arbitrary policy, let $P^\circ$ be the law of the observed history under these means and $Q_j^\circ$ the law when only the mean of arm $j$ changes to $1/2-\theta\Delta_j$. With $f_p(y)=p^y(1-p)^{1-y}$, define
\begin{equation}
Z_{j,t}=\prod_{\substack{s\le t\\ I_s=j}}
\frac{f_{1/2-\theta\Delta_j}(Y_s)}
     {f_{1/2+\theta\Delta_j}(Y_s)},\qquad Z_{j,0}=1.
\label{eq:unrestricted-lr}
\end{equation}
Both laws assign the same action probabilities to a given history, so $Z_{j,t}$ is the likelihood ratio of $Q_j^\circ$ to $P^\circ$ through round $t$. It is a function of past actions and observed losses that the environment can compute without knowing the policy.

\paragraph{Construction of the alternative environments.}
We exchange the gap parameters of arms $1$ and $j$, so that $a_1=\Delta_j$, $a_j=0$, and $a_i=\Delta_i$ otherwise. The environment $\widetilde{\calE}_j$ starts from $V_0=0$. In round $t$, it draws losses as under $Q_j^\circ$ if
\begin{equation}
V_{t-1}+\Delta_{\max} Z_{j,t-1}\le C
\label{eq:unrestricted-rule}
\end{equation}
holds and has held in every preceding round. After such a round, it sets
\begin{equation}
V_t=V_{t-1}+Z_{j,t-1}a_{I_t}.
\label{eq:unrestricted-update}
\end{equation}
From the first round in which \eqref{eq:unrestricted-rule} fails, it draws independent Bernoulli losses with means $1/2+a_i$ and keeps $V_t$ constant. The decision to change the means precedes the current action. For example, if the policy always selects arm~$1$, then $Z_{j,t}=1$ holds throughout and $V_t$ increases by $\Delta_j$ in each round before the change. Let $D_t$ be the indicator that the losses in round $t$ are drawn as under $Q_j^\circ$. We apply the same recursion to histories under $P^\circ$ and $Q_j^\circ$.

Arm $j$ is conditionally optimal throughout. The conditional gap of arm $i$ relative to arm $j$ is at least $\theta a_i$ in the rounds with $D_t=1$ and equals $a_i$ in the other rounds. For any policy, we have
\begin{equation}
\begin{aligned}
\E_{\widetilde{\calE}_j}\sqb{\sum_{t=1}^T D_t a_{I_t}}
&=\E_{Q_j^\circ}\sqb{\sum_{t=1}^T D_t a_{I_t}}\\
&=\E_{P^\circ}\sqb{\sum_{t=1}^T D_t Z_{j,t-1}a_{I_t}}\\
&=\E_{P^\circ}[V_T]\le C.
\end{aligned}
\label{eq:unrestricted-budget}
\end{equation}
Indeed, the law under $\widetilde{\calE}_j$ agrees with $Q_j^\circ$ before the first round with $D_t=0$, and $D_t$ is determined before round $t$. The likelihood ratio through the choice of $I_t$, before observing $Y_t$, is $Z_{j,t-1}$. The last inequality holds on every history by \eqref{eq:unrestricted-rule}. Thus, the expected sum of the gap parameters of the selected arms minus the regret is at most $C$, proving $\widetilde{\calE}_j\in\calS_{K,T}(\bm{\Delta},C)$ for every $j$. We also obtain
\begin{equation}
R_T(\pi,\widetilde{\calE}_j)\ge\theta\E_{P^\circ}[V_T].
\label{eq:unrestricted-pay}
\end{equation}

\paragraph{A lower bound on $\E_{P^\circ}[V_T]$.}
Let $\sigma=\min\{T,\inf\{t:W_t\ge C/2\}\}$ and $A=\{W_T<C/2\}=\{W_\sigma<C/2\}$. The distribution of $H_\sigma$ under $P^\circ$ is the same as in $\calE_0$. If $P^\circ(A^c)\ge1/8$ holds, \eqref{eq:unequal-identity} gives $R_T(\pi,\calE_0)\ge\theta C/16$. Otherwise, we have $P^\circ(A)>7/8$. Since $W_\sigma\le C$ holds, \eqref{eq:unequal-kl} gives
\begin{equation*}
\sum_{j>1}\frac{\KL(P^\circ_\sigma,Q_{j,\sigma}^\circ)}{S\Delta_j}
\le h/16.
\end{equation*}
Since the weights $1/(S\Delta_j)$ sum to one, some $j$ satisfies $\KL(P^\circ_\sigma,Q_{j,\sigma}^\circ)\le h/16$. Fix such a $j$. Let $B$ be the event that $Z_{j,t}$ falls below $e^{-h/2}$ at some $t\le\sigma$. Decomposing $B$ according to the first such time gives $Q_j^\circ(B)\le e^{-h/2}P^\circ(B)$. Since $H_\sigma$ determines whether $B$ occurs, the data processing inequality applied to $\mathbbm{1}\sqb{B}$ gives
\begin{equation*}
P^\circ(B)\le 1/8+2\log(2)/h<1/4.
\end{equation*}
Under $P^\circ$, the likelihood ratio is a nonnegative martingale starting at one. Stopping it at the first value above $2$ or at $T$ gives $P^\circ(\max_{t\le T}Z_{j,t}>2)\le1/2$. Since $\sigma=T$ on $A$, we conclude that
\begin{equation*}
P^\circ\p{A,\ e^{-h/2}\le Z_{j,t}\le2\ \text{for all }0\le t\le T}>1/8.
\end{equation*}

On this event, if \eqref{eq:unrestricted-rule} ever fails, we have $V_T>C-2\Delta_{\max}\ge C/3$. If it always holds, then $W_T<C/2$ implies $\Delta_{\min}(T-N_1(T))<C/2$ and hence $N_1(T)>T/2$ by \eqref{eq:unrestricted-size}. The selections of arm $1$ alone give
\begin{equation*}
V_T\ge e^{-h/2}\Delta_j N_1(T)\ge C/2.
\end{equation*}
Consequently, \eqref{eq:unrestricted-pay} gives $R_T(\pi,\widetilde{\calE}_j)\ge\theta C/24=\sqrt{CSh}/384$. Only the choice among the $K$ environments depends on the policy.
\end{proof}

\subsection{A Lower Bound on a Single Environment}
\label{sec:testing}

A lower bound on $\calE_0$ alone requires a condition on the policy, because always selecting arm~$1$ gives zero regret on $\calE_0$. We consider policies whose regret in the stochastic regime is at most a constant times $\sqrt{KT}$.

\begin{definition}[Policies with regret at most $b\sqrt{KT}$ in the stochastic regime]
\label{def:policy}
Let $\calB_K$ be the class of all environments in the stochastic regime. For $b\ge1$, define
\begin{equation}
\calA_b(K,T)=
\cb{\pi:\sup_{\nu\in\calB_K}R_T(\pi,\nu)\le b\sqrt{KT}}.
\label{eq:policy-class}
\end{equation}
\end{definition}

The class $\calA_b(K,T)$ contains every policy with pseudo-regret at most $b\sqrt{KT}$ in the adversarial regime. For example, the regret of Tsallis-INF with importance-weighted estimators is at most $4\sqrt{KT}+1$ \citep[Theorem 1]{Zimmert2021tsallisinf}, so the class is nonempty for $b\ge5$.

\paragraph{Equal gap parameters.}
For equal gap parameters, we use the notation
\begin{equation}
m=K-1,\quad n=\lfloor C/\Delta\rfloor,\quad L=\log(T/n).
\label{eq:parameters}
\end{equation}

\begin{theorem}[Lower bound for equal gap parameters]
\label{thm:main}
Let $K\ge2$, $b\ge1$, $0<\Delta\le1/4$, and $C>0$. Assume that
\begin{equation}
2\le n<T,\quad L\ge16+4\log b,\quad n\ge\frac{mL}{64\Delta^2}.
\label{eq:conditions}
\end{equation}
There exists a single environment $\calE_0\in\calS_{K,T}(\Delta,C)$ such that every $\pi\in\calA_b(K,T)$ satisfies
\begin{equation}
\begin{aligned}
R_T(\pi,\calE_0)
&\ge\frac1{32}\sqrt{mn\log(T/n)}\\
&\ge\frac1{32\sqrt2}
\sqrt{\frac{Cm}{\Delta}\log\p{\frac{T\Delta}{C}}}.
\end{aligned}
\label{eq:main-lower}
\end{equation}
Arm $1$ is conditionally optimal in every round, and the smallest corruption level of $\calE_0$ is $C$.
\end{theorem}

The proof uses the following bound on regret in $\calE_0$. For $B>0$, let
\begin{equation}
\Lambda=\log\p{\frac{\varepsilon(T-n)}{B}}.
\label{eq:lambda}
\end{equation}

\begin{proposition}[Lower bound on regret in $\calE_0$]
\label{prop:finite}
For the construction in Sections~\ref{sec:construction} and~\ref{sec:alternatives}, suppose $R_T(\pi,\calE_j)\le B$ holds for every $j\ne1$ and some $B>0$. If $\Lambda>0$ holds, then we have
\begin{equation}
R_T(\pi,\calE_0)\ge
\varepsilon n\max\cb{0,1-\frac{d_\varepsilon n/m+\log2}{\Lambda}}.
\label{eq:finite}
\end{equation}
\end{proposition}

On $A$, arm $1$ is selected more than $T-n$ times and incurs regret $\varepsilon$ per selection under $Q_j$. Hence $Q_j(A)\le B/(\varepsilon(T-n))=e^{-\Lambda}$. By the data processing inequality, \eqref{eq:kl} gives $d_\varepsilon\E_P[N_j(\sigma)]\ge P(A)\Lambda-\log2$. Summing over $j\ne1$ and using $M_\sigma\le n$ bounds $P(A)$. On $A^c$, the conditional gaps sum to at least $\varepsilon n$, giving \eqref{eq:finite} (Appendix~\ref{app:proof-finite}).

To prove Theorem~\ref{thm:main}, choose $\varepsilon=\sqrt{mL/n}/16$ and $B=b\sqrt{KT}$ in Proposition~\ref{prop:finite}. Conditions \eqref{eq:conditions} imply $\varepsilon\le\Delta/2$, $d_\varepsilon n/m\le L/16$, and $\Lambda\ge L/4$. Thus, we have $P(A)\le1/4+4\log2/L<1/2$, which gives $R_T(\pi,\calE_0)\ge\varepsilon n/2=\sqrt{mnL}/32$. Then, $C/\Delta<n+1\le3n/2$ and $T/n\ge e^{16}$ give the second inequality in \eqref{eq:main-lower} and $C\le(\Delta-\varepsilon)T$ (Appendix~\ref{app:constants}).

The corruption level $C$ of $\calE_0$ can be smaller than the expected total amount of corruption needed to obtain $\calE_0$ from an environment in the stochastic regime with gap $\Delta$. Always selecting arm~$1$ keeps the gaps of the other arms in $\calE_0$ at $\varepsilon\le\Delta/2$. Under this policy, any coupling of $\calE_0$ with an environment in the stochastic regime with gap $\Delta$ therefore requires an expected total amount of corruption of at least $(\Delta-\varepsilon)T/2$, which is larger than $C$ (Appendix~\ref{app:slack}).

\paragraph{Arm-dependent gap parameters.}
The same argument applies with $W_t$ in place of $M_t$, and $S$, $\Delta_{\min}$, $\bar\Delta$, and $h$ as in Theorem~\ref{thm:unrestricted}.

\begin{theorem}[Lower bound for arm-dependent gap parameters]
\label{thm:unequal}
Let $K\ge2$, $b\ge1$, and $C>0$. Suppose $C\ge Sh/64$ and $h\ge16+4\log(b\bar\Delta/\Delta_{\min})$ hold. There is a single environment $\calE_0\in\calS_{K,T}(\bm{\Delta},C)$ on which every $\pi\in\calA_b(K,T)$ satisfies
\begin{equation}
R_T(\pi,\calE_0)\ge\frac{1}{64}\sqrt{CSh}.
\label{eq:unequal-lower}
\end{equation}
Arm $1$ is conditionally optimal in every round, and the smallest corruption level of $\calE_0$ is $C$.
\end{theorem}

For each $j>1$, the alternative changes the mean of arm $j$ from $1/2+\theta\Delta_j$ to $1/2-\theta\Delta_j$. We compare the distributions of the observed history in $\calE_0$ and in this alternative through the first round $\sigma$ in which $W_t\ge C/2$ holds, or round $T$ if there is none. The sum of these relative entropies over $j>1$ with weights $1/\Delta_j$ is at most $16\theta^2\E_P[W_\sigma]$ under the law $P$ of $\calE_0$ (Appendix~\ref{app:unequal}). Summing the weights gives the factor $S$ in \eqref{eq:unequal-lower}.

\paragraph{Consistent policies.}
We call a family of policies $(\pi_T)_{T\ge1}$ consistent if $R_T(\pi_T,\nu)=o(T^\gamma)$ holds for every fixed $\nu\in\calB_K$ and every $\gamma>0$, which is the condition in equation~(1.10) of \citet{Lai1985asymptoticallyefficient}. This condition controls the regret on each fixed environment, whereas the alternative environments in the proofs of Theorems~\ref{thm:main} and~\ref{thm:unequal} vary with $T$. For fixed $K$ and gap parameters and $C=T^\alpha$ with $0<\alpha<1$, we construct a consistent family whose regret on $\calE_0$ in either theorem is $O((\log T)^3)$. Consistency therefore does not imply the lower bounds in these theorems. For equal gap parameters, the regret of this family on $\calE_0$ even tends to zero, both for this choice of $C$ and for $C=\Delta T/\log T$ (Appendix~\ref{app:pointwise-consistency}).

\section{Matching the Refined Upper Bound}
\label{sec:upper}

We first give conditions under which Theorem~\ref{thm:unrestricted} matches the regret bound for Tsallis-INF for a fixed number of rounds. We then determine the minimax rate uniformly over $C$ and show how it changes when all losses are drawn before the first round.

\subsection{Matching Bounds for a Fixed Number of Rounds}
\label{sec:finite-minimax}

Let $\pi_{\mathrm{RV}}$ be Tsallis-INF with reduced-variance (RV) estimators and learning rate $4/\sqrt t$. With $S$, $\bar\Delta$, and $h$ as in Theorem~\ref{thm:unrestricted}, let
\begin{equation}
D=\sqrt{CSh},\quad J_T=28K\log T+\tfrac32\sqrt K+30.
\label{eq:upper-notation}
\end{equation}
For $C>0$ with $S(1+\log(T\bar\Delta/S))\le C\le T\bar\Delta$, \citet[Theorem~3, equation~(7)]{Masoudian2021} gives
\begin{equation}
\begin{aligned}
&\sup_{\calE\in\calS_{K,T}(\bm{\Delta},C)}R_T(\pi_{\mathrm{RV}},\calE)\\
&\quad\le\sqrt{CS}(\sqrt h+5)
+S(h+\sqrt{2h}+2)+J_T.
\end{aligned}
\label{eq:known-upper}
\end{equation}
The same policy satisfies the regret bound in the adversarial regime
\begin{equation}
R_T(\pi_{\mathrm{RV}},\calE)
\le2\sqrt{KT}+10K\log T+16
\label{eq:known-adversarial}
\end{equation}
from \citet[Theorem 1]{Zimmert2021tsallisinf}.

\begin{corollary}[Matching bounds for the minimax regret]
\label{cor:matching}
Under the assumptions of Theorem~\ref{thm:unrestricted}, suppose $J_T\le D$ holds. Then, we have
\begin{equation}
D/384\le\calR(K,T,\bm{\Delta},C)\le12D.
\label{eq:matching}
\end{equation}
\end{corollary}

For $C<S(1+\log(T\bar\Delta/S))$, we use equation~(6) of \citet[Theorem~3]{Masoudian2021} instead of \eqref{eq:known-upper} (Appendix~\ref{app:matching-proof}).

\subsection{The Minimax Rate for All Values of the Corruption Level}
\label{sec:asymptotic}

For $C\ge0$, we define $F_T(C)=S\log T+\sqrt{CS\log_+(T\bar\Delta/C)}$, where $\log_+(z)=\max\{1,\log z\}$. Throughout, we set $C\log_+(u/C)=0$ at $C=0$ for $u>0$ by continuity.

\begin{corollary}[All values of the corruption level]
\label{cor:all-slack}
Fix $K\ge2$ and a vector of gap parameters $\bm{\Delta}$ with one zero and all other entries in $(0,1/4]$. As $T\to\infty$, uniformly over $C\ge0$, we have
\begin{equation}
\calR(K,T,\bm{\Delta},C)
=\Theta\p{\min\{\sqrt{KT},F_T(C)\}}.
\label{eq:all-slack}
\end{equation}
The constants and the threshold on $T$ may depend on $K$ and $\bm{\Delta}$.
\end{corollary}

The lower bound combines Theorem~\ref{thm:unrestricted} with a lower bound in the stochastic regime, and Tsallis-INF with RV estimators attains the upper bound for every $C$ (Appendix~\ref{app:all-slack}). When $\log T=o(C_T)$ and $C_T=o(T\bar\Delta)$ hold, the rate is $\Theta(\sqrt{C_TS\log(T\bar\Delta/C_T)})$. We specialize this expression to two choices of $C_T$ for equal gap parameters.

\begin{corollary}[Two choices of the corruption level]
\label{cor:poly}
Fix $K\ge2$, $0<\Delta\le1/4$, and $0<\alpha<1$. As $T\to\infty$, we have
\begin{equation}
\begin{aligned}
\calR(K,T,\Delta,T^\alpha)
&=\Theta\p{\sqrt{\frac m\Delta(1-\alpha)T^\alpha\log T}},\\
\calR(K,T,\Delta,\Delta T/\log T)
&=\Theta\p{\sqrt{\frac{mT\log\log T}{\log T}}}.
\end{aligned}
\label{eq:polynomial}
\end{equation}
\end{corollary}

For $C_T=\Delta T/\log T$, replacing $\log(T\Delta/C_T)$ by $\log T$ would overstate the rate by a factor of order $\sqrt{\log T/\log\log T}$ (Appendix~\ref{app:asymptotic-proof}).

\subsection{Oblivious Loss Sequences}
\label{sec:oblivious}

An oblivious environment draws the entire loss matrix before the first round, independently of the decision-maker's randomization. We write $\calR^{\mathrm{obl}}$ for $\calR$ restricted to oblivious environments.

\begin{theorem}[Oblivious losses]
\label{thm:oblivious-rate}
Fix $K\ge2$ and a vector of gap parameters as in Corollary~\ref{cor:all-slack}. As $T\to\infty$, uniformly over $C\ge0$, we have
\begin{equation}
\calR^{\mathrm{obl}}(K,T,\bm{\Delta},C)
=\Theta\p{\min\{\sqrt{KT},S\log T+\sqrt{CS}\}}.
\label{eq:obl-all}
\end{equation}
The constants and the threshold on $T$ may depend on $K$ and $\bm{\Delta}$.
\end{theorem}

For $\log T=o(C_T)$ and $C_T=o((\log T)^2)$, \eqref{eq:all-slack} and \eqref{eq:obl-all} give rates of order $\sqrt{C_T\log T}$ and $\log T$ for adaptive and oblivious losses, respectively. For $(\log T)^2=O(C_T)$ and $C_T=o(T)$, the rate for adaptive losses exceeds that for oblivious losses by a factor of order $\sqrt{\log(T\bar\Delta/C_T)}$.

To attain \eqref{eq:obl-all}, we select the arm drawn by Tsallis-INF with RV estimators. We use its observed loss in the update with a fixed probability $q\in(0,1)$ and replace the loss by zero otherwise. This choice is independent of the loss matrix, the random draws used to select arms, and the choices in other rounds. The policy uses neither $C$ nor the gap parameters. When the loss vectors are independent across rounds, Tsallis-INF with RV estimators attains the same rate without this replacement (Appendix~\ref{app:independent}).

Let $g_{t,i}$ denote the conditional mean of $\ell_{t,i}-\ell_{t,i^*}$ given the pairs of arms and losses used in the past updates, and let $\Gamma=\E\sum_t\max_i\{\Delta_i-g_{t,i}\}$. To bound $\Gamma$, we apply the self-bounding constraint, which holds for every policy, to a second policy. In rounds in which we replace the loss by zero, the second policy selects an arm maximizing $\Delta_i-g_{t,i}$, but its update still uses the arm drawn by Tsallis-INF with RV estimators and the loss zero. In all other rounds, the two policies agree. With the same loss matrix and random draws, both policies therefore use the same pairs in their updates.

For $C<T\Delta_{\min}$, the self-bounding constraint for the second policy gives $(1-q)\Gamma\le C+qR$, where $R$ is the first policy's pseudo-regret. Lemma~\ref{lem:signed-gap} gives $qR\le c_1\log(eT)+c_2\sqrt\Gamma$, with constants depending on $K$, $\bm{\Delta}$, and $q$. Combining the inequalities gives the upper bound on this interval, and \eqref{eq:known-adversarial} suffices for $C\ge T\Delta_{\min}$. Independent Bernoulli losses give the lower bound (Appendix~\ref{app:mask}).

\section{Contextual Bandits}
\label{sec:contextual}

Let $d\ge1$ be the number of contexts and $K\ge2$ the number of actions. Let $\calF=\{1,\ldots,K\}^{\{1,\ldots,d\}}$ be the set of all mappings from contexts to actions. The decision-maker observes the context $X_t$ before selecting $I_t$ and then observes the loss of the selected action. Conditional on the past and the current context, the loss vector is independent of the random draw used to select the current action. Define
\begin{equation}
R_T^{\mathrm{ctx}}=
\Exp{\sum_{t=1}^T\ell_{t,I_t}}-
\min_{f\in\calF}\Exp{\sum_{t=1}^T\ell_{t,f(X_t)}}.
\label{eq:ctx-regret}
\end{equation}
For a given distribution of the context sequence, an environment belongs to $\calS^{\mathrm{ctx}}_{d,K,T}(\Delta,C)$ if some fixed $f^*\in\calF$ minimizes the expected cumulative loss in \eqref{eq:ctx-regret} under every policy and satisfies
\begin{equation}
R_T^{\mathrm{ctx}}\ge
\Delta\Exp{\sum_{t=1}^T\mathbbm{1}\sqb{I_t\ne f^*(X_t)}}-C
\label{eq:ctx-sb}
\end{equation}
under every policy. In the stochastic regime, conditional on the contexts, the loss vectors are independent across rounds and the distribution of each depends only on its context.

\subsection{Lower Bounds}
\label{sec:ctx-lower}

We consider two distributions of the context sequence. In the first, the sequence is deterministic and each context occurs $T/d$ times, where $d$ divides $T$. In the second, the contexts are independent uniform draws from $\{1,\ldots,d\}$, independent of the environment's and decision-maker's randomization.

\begin{theorem}[Minimax lower bound for contextual bandits]
\label{thm:contextual}
Let $K\ge2$, $0<\Delta\le1/4$, and $C>0$, and consider either distribution of the context sequence. With $m$, $n$, and $L$ in \eqref{eq:parameters}, suppose $2\le n<T$ holds and
\begin{equation}
L\ge16+4\log d,\qquad n\ge dmL/(64\Delta^2).
\label{eq:ctx-conditions}
\end{equation}
There exist $1+d(K-1)$ environments in $\calS^{\mathrm{ctx}}_{d,K,T}(\Delta,C)$ such that, for every policy, at least one of them satisfies
\begin{equation}
\begin{aligned}
R_T^{\mathrm{ctx}}&\ge\tfrac1{32}\sqrt{dmnL}\\
&\ge\frac1{32\sqrt2}
\sqrt{\frac{Cdm}{\Delta}\log\p{\frac{T\Delta}{C}}}.
\end{aligned}
\label{eq:ctx-lower}
\end{equation}
The smallest corruption level of each environment is $C$.
\end{theorem}

The first environment is $\calE_0$ in \eqref{eq:environment} with $\varepsilon=\sqrt{dmL/n}/9$ and $M_t=\sum_{s=1}^t\mathbbm{1}\sqb{I_s\ne1}$ across all contexts. For each context $x$ and action $j\ne1$, we compare $\calE_0$ through the stopping time \eqref{eq:stopping} with an environment in the stochastic regime in which only the mean loss of action $j$ at context $x$ changes. The $d(K-1)$ relative entropies sum to $d_\varepsilon\E[M_\sigma]$, so at least one of them is at most $L/18$ if the regret on $\calE_0$ is less than $\sqrt{dmnL}/32$. As in Section~\ref{sec:unrestricted}, the alternative environment for this pair uses the likelihood ratio to decide when to change the gaps and therefore satisfies the self-bounding constraint. When contexts are random, we also bound the probability that a context occurs fewer than $T/(2d)$ times (Appendix~\ref{app:contextual-proof}).

\subsection{Upper Bound and Minimax Regret}
\label{sec:ctx-minimax}

Running Tsallis-INF with RV estimators separately at each context gives an upper bound that matches Theorem~\ref{thm:contextual} under the conditions in Appendix~\ref{app:ctx-matching}. Let $a=5/4$, $S=(K-1)/\Delta$, $H=T/d$, and $h=\log(T\Delta/C)$. We define $\lambda_H=\log H$ if the sequence is deterministic and each context occurs $H$ times and $\lambda_H=\log(1+H)$ otherwise, and set $J_H=28K\lambda_H+3\sqrt K/2+30$.

\begin{proposition}[Upper bound for contextual bandits]
\label{prop:ctx-upper}
Let $0<\Delta\le1$. Suppose the context sequence is deterministic or drawn independently of the decision-maker's and environment's randomization, and revealed to the decision-maker one context at a time. If $H\Delta^2\ge a^2(K-1)$ holds and $C>0$ satisfies
\begin{equation}
a^2dS\p{\log\p{\frac{H\Delta^2}{a^2(K-1)}}+1}
\le C\le T\Delta,
\label{eq:ctx-upper-range}
\end{equation}
then, for any environment in $\calS^{\mathrm{ctx}}_{d,K,T}(\Delta,C)$, running Tsallis-INF with RV estimators separately at each context gives
\begin{equation}
\begin{aligned}
R_T^{\mathrm{ctx}}
\le{}&a\sqrt{dCS}(\sqrt h+2)\\
&+a^2dS(h+\sqrt{2h}+2)+dJ_H.
\end{aligned}
\label{eq:ctx-upper}
\end{equation}
The pseudo-regret of this policy in the adversarial regime is at most $2\sqrt{dKT}+d(10K\lambda_H+16)$.
\end{proposition}

Order the rounds by the number of previous occurrences of their contexts. If the $k$th occurrence of a context has position $s$, then $s\le dk$ holds. This lets us apply \citet[Theorem~4]{Masoudian2021} with a single corruption level $C$ across all contexts (Appendix~\ref{app:ctx-upper}).

For either distribution of the context sequence, let $\calR^{\mathrm{ctx}}$ denote the infimum over all policies of the worst-case regret over $\calS^{\mathrm{ctx}}_{d,K,T}(\Delta,C)$, and define $F_T^{\mathrm{ctx}}(C)=dS\log T+\sqrt{dCS\log_+(T\Delta/C)}$.

\begin{corollary}[Minimax regret for all corruption levels]
\label{cor:ctx-all-slack}
Fix $d,K,\Delta$ with $0<\Delta\le1/4$. For both distributions of the context sequence, as $T\to\infty$, uniformly over $C\ge0$, we have
\begin{equation}
\calR^{\mathrm{ctx}}=\Theta\p{\min\cb{\sqrt{dKT},\,F_T^{\mathrm{ctx}}(C)}}.
\label{eq:ctx-matching}
\end{equation}
The constants and the threshold on $T$ may depend on $d$, $K$, and $\Delta$.
\end{corollary}

\section{Partial Monitoring and Graph Feedback}
\label{sec:partial-monitoring}

In a finite partial monitoring game, the decision-maker knows the loss matrix $\mathsf L$ and feedback matrix $\Phi$. Conditional on the past, the outcome $Y_t$ and the random draw used to select $I_t$ are independent. The decision-maker incurs loss $\ell_{t,I_t}=\mathsf L_{I_t,Y_t}$ and observes only $\Phi_{I_t,Y_t}$. We use \eqref{eq:regret} with $\ell_{t,i}=\mathsf L_{i,Y_t}$ and history $H_{t-1}=((I_s,\Phi_{I_s,Y_s}))_{s<t}$. For gap parameters $\bmdelta=(\delta_1,\ldots,\delta_K)$, the self-bounding constraint requires $R_T\ge\E[\sum_t\delta_{I_t}]-C$ for every policy \citep{Tsuchiya2023bestof}.

In the binary bandit game, $\mathsf L_{i,y}=\Phi_{i,y}=y_i$ for $y\in\{0,1\}^K$, so Theorem~\ref{thm:unrestricted} applies when the assignment of the gap parameters is unknown. We now consider a game in which observing the loss difference between the two potentially optimal actions requires selecting a third action.

\subsection{A Globally Observable Game}
\label{sec:hard-game}

Let the outcomes be $0$ and $1$, and take
\begin{equation}
\mathsf L=\begin{pmatrix}1/2&1/2\\0&1\\1&1\end{pmatrix},
\qquad
\Phi=\begin{pmatrix}\star&\star\\\star&\star\\0&1\end{pmatrix}.
\label{eq:hard-game}
\end{equation}
For an outcome distribution with $p=\Pr(Y_t=1)$, the expected losses are $(1/2,p,1)$. Action $1$ is optimal for $p\ge1/2$, action $2$ is optimal for $p\le1/2$, and both give constant feedback. Action $3$ reveals their loss difference and its loss is always $1/2$ larger than that of action $1$. The game is globally observable but not locally observable (Appendix~\ref{app:pm-cells}), and its minimax regret in the adversarial regime has order $T^{2/3}$ \citep{lattimore2020bandit}.

If action $1$ were optimal in every environment, always selecting it would give zero regret. We therefore let either action $1$ or action $2$ be optimal, and the decision-maker does not know which. Let $\calS_G(T,\Delta,C)$ be the class of nonanticipating environments for which some action $i^*\in\{1,2\}$ is the unique best fixed action under every policy, and the self-bounding constraint holds for every policy with gap parameters $(0,\Delta,1/2)$ if $i^*=1$ and $(\Delta,0,1/2)$ if $i^*=2$.

\begin{theorem}[Minimax lower bound for partial monitoring]
\label{thm:pm}
Let $0<\Delta\le1/4$ and $C>0$. With $n$ and $L$ in \eqref{eq:parameters}, suppose $2\le n<T$ holds and
\begin{equation}
L\ge24,\qquad n\ge L/(64\Delta^3).
\label{eq:pm-conditions}
\end{equation}
For the game \eqref{eq:hard-game}, there exist two environments in $\calS_G(T,\Delta,C)$ such that, for every policy, at least one of them satisfies
\begin{equation}
\begin{aligned}
R_T&\ge n^{2/3}L^{1/3}/16\\
&\ge \frac{1}{16\,2^{2/3}}
\p{\frac{C^2}{\Delta^2}\log\p{\frac{T\Delta}{C}}}^{1/3}.
\end{aligned}
\label{eq:pm-lower}
\end{equation}
The smallest corruption level of each environment is $C$.
\end{theorem}

\begin{proof}
Let $\varepsilon=(L/n)^{1/3}/6$ and $\rho=\Delta-\varepsilon$. By \eqref{eq:pm-conditions}, we have $\varepsilon\le2\Delta/3$ and $n\ge24$ (Appendix~\ref{app:pm-constants}). In the first environment $\calE_0$, we use the functions in \eqref{eq:potential} to generate outcomes given the past actions and feedback $H_{t-1}$ according to
\begin{equation}
Y_t\mid H_{t-1}\sim\operatorname{Ber}(1/2+g(N_2(t-1))).
\label{eq:pm-target}
\end{equation}
The conditional gaps of actions $2$ and $3$ relative to action $1$ are $g(N_2(t-1))$ and $1/2$, so action $1$ is uniquely optimal under every policy. Summing the conditional gaps of the selected actions gives
\begin{equation}
\begin{aligned}
R_T(\pi,\calE_0)
={}&\Delta\E[N_2(T)]-\E[u(N_2(T))]\\
&+\tfrac12\E[N_3(T)].
\end{aligned}
\label{eq:pm-identity}
\end{equation}
Since $u\le C$ holds, we have $\calE_0\in\calS_G(T,\Delta,C)$.

\paragraph{Relative entropy at the stopping time.}
Fix a policy, and let $P^\circ$ and $Q^\circ$ be the laws of the observed history when outcomes are independent draws from $\operatorname{Ber}(1/2+\varepsilon)$ and $\operatorname{Ber}(1/2-\varepsilon)$, respectively. Let $\sigma=\min\{T,\inf\{t:N_2(t)=n\}\}$. Through round $\sigma$, the law of the history in $\calE_0$ is $P^\circ$. Let $P_\sigma^\circ$ and $Q_\sigma^\circ$ be the distributions of the actions and feedback through round $\sigma$. Only action $3$ reveals the outcome. With $R_0=R_T(\pi,\calE_0)$, the calculation in Appendix~\ref{app:likelihood} and \eqref{eq:pm-identity} give
\begin{equation}
\KL(P_\sigma^\circ,Q_\sigma^\circ)=d_\varepsilon\E_{P^\circ}[N_3(\sigma)]
\le 2d_\varepsilon R_0.
\label{eq:pm-kl}
\end{equation}
If $R_0\ge3\varepsilon n/8$ holds, then $\calE_0$ satisfies the first inequality of \eqref{eq:pm-lower}. Suppose instead that $R_0<3\varepsilon n/8$. For $A=\{N_2(T)<n\}=\{N_2(\sigma)<n\}$, \eqref{eq:pm-identity} gives $R_0\ge\varepsilon n P^\circ(A^c)$ and hence $P^\circ(A^c)<3/8$. Since $d_\varepsilon\le16\varepsilon^2$ holds by \eqref{eq:d}, the relative entropy in \eqref{eq:pm-kl} is less than $12\varepsilon^3n=L/18$.

\paragraph{The second environment.}
Let $Z_t$ be the likelihood ratio of $Q^\circ$ to $P^\circ$ through round $t$. As in Section~\ref{sec:unrestricted}, we use it to decide when to increase the gaps. With $J_t=\mathbbm{1}\sqb{I_t\ne2}$, let $\rho_t\in[0,\rho]$, $V_t$, and $\tau$ be as in Appendix~\ref{app:switch}. The reduction $\rho_t$ equals $\rho$ before round $\tau$, $(C-V_{\tau-1})/Z_{\tau-1}$ in round $\tau$, and zero thereafter, so that $V_T=\sum_{t=1}^TZ_{t-1}\rho_tJ_t$ is at most $C$ on every history. The environment $\widetilde{\calE}$ generates outcomes according to
\begin{equation}
Y_t\mid H_{t-1}\sim\operatorname{Ber}(1/2-\Delta+\rho_t).
\label{eq:pm-alternative}
\end{equation}
Before round $\tau$, this distribution is $\operatorname{Ber}(1/2-\varepsilon)$, as under $Q^\circ$. The conditional gaps of actions $1$ and $3$ relative to action $2$ are $\Delta-\rho_t$ and $1/2+\Delta-\rho_t$. Both are at least $\varepsilon$, so action $2$ is uniquely optimal under every policy. The gap parameters $(\Delta,0,1/2)$ exceed the conditional gaps by at most $\rho_tJ_t$ at the selected action. Since Lemma~\ref{lem:switch} holds for every policy, we obtain $\widetilde{\calE}\in\calS_G(T,\Delta,C)$ and
\begin{equation}
R_T(\pi,\widetilde{\calE})
\ge\varepsilon\E_{\widetilde{\calE}}\sqb{\sum_{t=1}^TJ_t}
\ge\frac\varepsilon\rho\E_{P^\circ}[V_T].
\label{eq:pm-pay}
\end{equation}

\paragraph{A lower bound on $\E_{P^\circ}[V_T]$.}
Let $B$ be the event that $Z_t<e^{-3L/4}$ holds for some $t\le\sigma$. Lemma~\ref{lem:switch} gives
\begin{equation*}
P^\circ(B)\le\frac43\p{\frac1{18}+\frac{\log2}{L}}<\frac18,
\end{equation*}
so $P^\circ(A\setminus B)>1/2$. We have $\sigma=T$ on $A$. If $\tau>T$ held on $A\setminus B$, the selections of actions other than $2$ would give
\begin{equation*}
V_T\ge\rho e^{-3L/4}(T-n)
\ge\frac{n\Delta}3\p{e^{L/4}-e^{-3L/4}}>C,
\end{equation*}
contradicting $V_T\le C$. Hence $P^\circ(\tau\le T)>1/2$, and Lemma~\ref{lem:switch} gives $\E_{P^\circ}[V_T]\ge C/2-\rho\ge3C/8$, where we use $C\ge n\Delta\ge24\rho$. By \eqref{eq:pm-pay} and $C\ge n\rho$, the regret on $\widetilde{\calE}$ is at least $3\varepsilon n/8=n^{2/3}L^{1/3}/16$. Appendix~\ref{app:pm-constants} proves the second inequality of \eqref{eq:pm-lower} and the claim about the smallest corruption levels.
\end{proof}

Up to and including round $\sigma$, each selection of action $3$ incurs regret $1/2$ and contributes $d_\varepsilon=O(\varepsilon^2)$ to the conditional relative entropy. Thus, we have $\KL(P_\sigma^\circ,Q_\sigma^\circ)=O(\varepsilon^2R_0)$. In Theorem~\ref{thm:main}, each selection of an arm other than $1$ through the stopping time incurs regret $\varepsilon$, so the relative entropy is $O(\varepsilon R_0)$. Equating $\varepsilon n$ with the regret needed to obtain relative entropy of order $L$ gives the exponents $2/3$ and $1/2$, respectively.

\subsection{A Matching Bound via Graph Feedback}
\label{sec:pm-upper}

The upper bound of \citet{Tsuchiya2024asimple} for globally observable games assumes that every action is Pareto optimal, whereas action $3$ is dominated by action $1$ in \eqref{eq:hard-game}. We therefore use their upper bound for bandits with graph feedback.

For the directed graph on three vertices with edge set
\begin{equation}
E_G=\{(1,1),(3,1),(3,2),(3,3)\},
\label{eq:weak-graph}
\end{equation}
let $(1/2,Y_t,1)$ be the loss vector. A selected vertex reveals the losses at its outgoing neighbors. Action $1$ reveals a known constant, action $2$ gives no observation, and action $3$ reveals $Y_t$ and two known constants. For every action, the feedback in either model determines the feedback in the other. Hence the two models have the same regret relative to each fixed action, the same numbers of selections, and the same smallest corruption level. Vertex $2$ is weakly observable and vertex $3$ observes all three vertices \citep{Alon2015onlinelearning}.

Theorem~\ref{thm:pm} therefore gives a lower bound over all policies for bandits with this graph. Conversely, we can run the algorithm of \citet[Corollary~11]{Tsuchiya2024asimple} in the game. For $0<\Delta\le1/4$, $C>0$, and $T\ge\Delta^{-3}+C/\Delta$, its regret on every environment in $\calS_G(T,\Delta,C)$ satisfies
\begin{equation}
\begin{aligned}
R_T\le A_G\bigg(&\frac{\log_{+}(T\Delta^3)}{\Delta^2}
+\p{\frac{C^2}{\Delta^2}\log_{+}\p{\frac{T\Delta}{C}}}^{1/3}\\
&+\p{\Delta^{-3}+C/\Delta}^{2/3}+1\bigg),
\end{aligned}
\label{eq:pm-upper}
\end{equation}
where $A_G$ depends only on the fixed game. By Theorems~7 and~10 of \citet{Tsuchiya2024asimple}, its regret in the adversarial regime is $O(T^{2/3})$ regardless of $C$. Let $\calR^G(T,\Delta,C)$ denote the minimax regret over $\calS_G(T,\Delta,C)$ and all policies, and define $F_T^G(C)=\Delta^{-2}\log T+(C^2\Delta^{-2}\log_+(T\Delta/C))^{1/3}$.

\begin{corollary}[Minimax regret for partial monitoring]
\label{cor:pm-all-slack}
Fix $0<\Delta\le1/4$. As $T\to\infty$, uniformly over $C\ge0$, we have
\begin{equation}
\calR^G(T,\Delta,C)=\Theta\p{\min\cb{T^{2/3},\,F_T^G(C)}}.
\label{eq:pm-matching}
\end{equation}
The constants and the threshold on $T$ may depend on $\Delta$.
\end{corollary}

The lower bound combines Theorem~\ref{thm:pm} with a lower bound in the stochastic regime, and the algorithm of \citet{Tsuchiya2024asimple} attains the upper bound for every $C$ (Appendix~\ref{app:pm-all-slack}). For example, the rate is of order $T^{2\alpha/3}(\log T)^{1/3}$ for $C=T^\alpha$ with $0<\alpha<1$ and $T^{2/3}(\log\log T)^{1/3}/(\log T)^{2/3}$ for $C=\Delta T/\log T$. The same rates hold for bandits with the graph \eqref{eq:weak-graph} (Appendix~\ref{app:graph}).

\section{Conclusion}
\label{sec:conclusion}

For intermediate values of $C$, we show that the factor $\log(T\bar\Delta/C)$ inside the square root is necessary for adaptive losses, even when the minimax regret is taken over all policies. For fixed $K$ and gap parameters, the term depending on $C$ in the minimax regret is of order $\sqrt{CS}$ for oblivious losses. Tsallis-INF with RV estimators attains this order when the loss vectors are independent across rounds, and randomly replacing observed losses by zero in its updates suffices under arbitrary dependence across rounds. For equal gap parameters, the lower bound increases by a factor of $\sqrt d$ when $d$ contexts occur equally often or are drawn independently and uniformly. In our partial monitoring game, each observation of the outcome incurs regret at least $1/2$ in the environments used for the lower bound, which gives the exponent $2/3$ on $C$.

\section*{Impact Statement}

We study limits on what a decision-maker can infer from partial feedback. The regret bounds describe the cost of exploration in mathematical models of sequential decision making. We do not anticipate specific societal or ethical consequences from these theoretical results.

\section*{AI Disclosure Statement}

Generative AI tools assisted with deriving and checking proofs and with drafting the text.

\onecolumn
\appendix
\setcounter{tocdepth}{2}
\renewcommand{\contentsname}{Contents of the Appendix}
{\setlength{\parskip}{0pt}\tableofcontents}
\clearpage

\section{Proofs for Section~\ref{sec:proof}}
\label{app:proofs}

We prove Lemmas~\ref{lem:identity} and~\ref{lem:kl}, Proposition~\ref{prop:finite}, and Theorems~\ref{thm:main} and~\ref{thm:unequal}. The proof of Theorem~\ref{thm:unrestricted} is in Section~\ref{sec:unrestricted}.

\subsection{Proof of Lemma~\ref{lem:identity}}
\label{app:proof-identity}

\begin{proof}
Arm $1$ has conditional mean loss $1/2$, while every other arm has a strictly larger conditional mean. Arm $1$ therefore attains the minimum in \eqref{eq:regret}. Taking conditional expectations gives
\begin{equation}
R_t(\pi,\calE_0)
=\Exp{\sum_{s=1}^t g(M_{s-1})\mathbbm{1}\sqb{I_s\ne1}}.
\label{eq:conditional-regret}
\end{equation}
Each selection of an arm other than $1$ increases $M_s$ by one. Hence the sum inside this expectation equals $\sum_{r=0}^{M_t-1}g(r)$. By \eqref{eq:potential}, we obtain
\begin{equation}
\sum_{r=0}^{M_t-1}g(r)=\Delta M_t-u(M_t).
\label{eq:telescoping}
\end{equation}
Both expressions in \eqref{eq:identity} follow because $u(0)=0$ and $\Delta x-\min\{C,(\Delta-\varepsilon)x\}=\max\{\varepsilon x,\Delta x-C\}$ hold.

Since $u(M_t)\le C$ holds, the self-bounding constraint follows for every policy. If $C\le(\Delta-\varepsilon)T$ holds, the policy that always selects arm $2$ has $M_T=T$ and $R_T=\Delta T-C$. A smaller corruption level cannot satisfy \eqref{eq:sb} for this policy with $i^*=1$. With $i^*\ne1$, the policy that always selects arm $1$ has zero regret, so \eqref{eq:sb} requires a corruption level of at least $\Delta T>C$.
\end{proof}

\subsection{Proof of Lemma~\ref{lem:kl}}
\label{app:likelihood}

\begin{proof}
For a history $h_s=((i_1,y_1),\ldots,(i_s,y_s))$ with $y_t\in\{0,1\}$, let $\pi_t(i_t\mid h_{t-1})$ be the decision-maker's action probability. Let $f_{t,a}(y\mid h_{t-1})$ and $f_a^{(j)}(y)$ denote the probability mass functions of the loss observed after selecting arm $a$ under $\calE_0$ and $\calE_j$. The probability of a history $h_s$ under $\calE_0$ is
\begin{equation}
P(H_s=h_s)
=\prod_{t=1}^s\pi_t(i_t\mid h_{t-1})
f_{t,i_t}(y_t\mid h_{t-1}).
\label{eq:joint}
\end{equation}
The same product with $f_{i_t}^{(j)}$ gives its probability under $Q_j$. All observation probabilities are strictly positive. Therefore a history has zero probability precisely when one of its action probabilities is zero, and the two laws have identical support.

Let $\calH_s$ consist of the histories $h_s$ for which the rule in \eqref{eq:stopping} gives $\sigma=s$. For $h_s\in\calH_s$, the events $\{H_\sigma=h_s\}$ and $\{H_s=h_s\}$ coincide. On the common support of $P_\sigma$ and $Q_{j,\sigma}$, applying \eqref{eq:joint} under both environments gives
\begin{equation}
\frac{P_\sigma(h_s)}{Q_{j,\sigma}(h_s)}
=\prod_{t=1}^s
\frac{f_{t,i_t}(y_t\mid h_{t-1})}{f_{i_t}^{(j)}(y_t)}.
\label{eq:likelihood-at-sigma}
\end{equation}
The action probabilities are equal in the numerator and the denominator because the decision-maker's private random draws are independent of the environment, so the same policy gives the same distribution over actions after a given observed history.

For every $t\le\sigma$, we have $M_{t-1}<n$. By \eqref{eq:prefix-condition}, the mean under $\calE_0$ of every arm other than $1$ is $1/2+\varepsilon$. Hence the factor for round $t$ in \eqref{eq:likelihood-at-sigma} equals one unless $i_t=j$. With
\begin{equation}
\begin{aligned}
f_+(y)&=(1/2+\varepsilon)^y(1/2-\varepsilon)^{1-y},\\
f_-(y)&=(1/2-\varepsilon)^y(1/2+\varepsilon)^{1-y},
\end{aligned}
\label{eq:mass-functions}
\end{equation}
we obtain
\begin{equation}
\log\frac{P_\sigma(H_\sigma)}{Q_{j,\sigma}(H_\sigma)}
=\sum_{t=1}^{\sigma}\mathbbm{1}\sqb{I_t=j}
\log\frac{f_+(Y_t)}{f_-(Y_t)}.
\label{eq:log-likelihood}
\end{equation}
The event $\{t\le\sigma\}$ is determined by $H_{t-1}$. Conditional on that event and $I_t=j$, the observation $Y_t$ has mass function $f_+$. Taking expectations in the finite sum yields
\begin{equation}
\begin{aligned}
&\KL(P_\sigma,Q_{j,\sigma})\\
&\quad=\sum_{t=1}^T
\E_P\sqb{\mathbbm{1}\sqb{t\le\sigma,I_t=j}
\log\frac{f_+(Y_t)}{f_-(Y_t)}}\\
&\quad=d_\varepsilon\sum_{t=1}^TP(t\le\sigma,I_t=j)\\
&\quad=d_\varepsilon\E_P[N_j(\sigma)].
\end{aligned}
\label{eq:kl-appendix}
\end{equation}
For the bound in \eqref{eq:d}, take $x=2\varepsilon$ in $\log((1+x)/(1-x))=2\int_0^x(1-z^2)^{-1}\,dz\le2x/(1-x^2)$. This gives $d_\varepsilon\le8\varepsilon^2/(1-4\varepsilon^2)\le16\varepsilon^2$ for $\varepsilon\le1/4$.
\end{proof}

\subsection{Proof of Proposition~\ref{prop:finite}}
\label{app:proof-finite}

\begin{proof}
Let $q=P(A)$ and $r_j=Q_j(A)$. On $A$, arm $1$ is selected more than $T-n$ times. Since it has gap $\varepsilon$ in $\calE_j$, we have
\begin{equation}
B\ge R_T(\pi,\calE_j)
\ge\varepsilon(T-n)Q_j(A).
\label{eq:alternative-error}
\end{equation}
Thus, we have $r_j\le e^{-\Lambda}<1$. For $q\in[0,1]$ and $r\in(0,1)$, we have
\begin{equation}
\operatorname{kl}(q,r)\ge q\log(1/r)-\log2.
\label{eq:entropy}
\end{equation}
Indeed, the term $(1-q)\log(1/(1-r))$ in $\operatorname{kl}(q,r)$ is nonnegative, and the entropy of a Bernoulli distribution is at most $\log2$. The cases $q\in\{0,1\}$ follow by continuity. Here all Bernoulli parameters lie in $(0,1)$, so $P_\sigma$ and $Q_{j,\sigma}$ are mutually absolutely continuous. If $r_j=0$ holds, then we have $q=0$, and the second inequality in \eqref{eq:binary} below reads $0\ge-\log2$.

By Lemma~\ref{lem:kl} and the data processing inequality applied to $\mathbbm{1}\sqb{A}$, we obtain
\begin{equation}
d_\varepsilon\E_P[N_j(\sigma)]
\ge\operatorname{kl}(q,r_j)\ge q\Lambda-\log2.
\label{eq:binary}
\end{equation}
Summing over the alternatives and using $M_\sigma\le n$ yields
\begin{equation}
m(q\Lambda-\log2)
\le d_\varepsilon\E_P[M_\sigma]
\le d_\varepsilon n.
\label{eq:sum-kl}
\end{equation}
Consequently,
\begin{equation}
q\le\frac{d_\varepsilon n/m+\log2}{\Lambda}.
\label{eq:probability}
\end{equation}
On $A^c$, the decision-maker has selected arms other than $1$ at least $n$ times, each at a conditional gap of at least $\varepsilon$. By Lemma~\ref{lem:identity}, we have
\begin{equation}
R_T(\pi,\calE_0)\ge\varepsilon n(1-q).
\label{eq:hit-regret}
\end{equation}
Combining \eqref{eq:probability} and \eqref{eq:hit-regret} with $R_T(\pi,\calE_0)\ge0$ proves the proposition.
\end{proof}

\subsection{Proof of Theorem~\ref{thm:main}}
\label{app:constants}

\begin{proof}
Let
\begin{equation}
\varepsilon=\frac1{16}\sqrt{\frac{mL}{n}},\qquad
B=b\sqrt{KT}.
\label{eq:choice}
\end{equation}
The last condition in \eqref{eq:conditions} gives $\varepsilon\le\Delta/2$. Moreover, we have $n\Delta\le C$, so \eqref{eq:prefix-condition} holds. Every $\calE_j$ with $j\ne1$ belongs to $\calB_K$, and hence every $\pi\in\calA_b(K,T)$ has regret at most $B$ on these alternatives.

The term $d_\varepsilon n/m$ satisfies
\begin{equation}
\frac{d_\varepsilon n}{m}
\le\frac{16\varepsilon^2n}{m}=\frac L{16}.
\label{eq:kl-choice}
\end{equation}
Because $K/m\le2$ and $T-n\ge T/2$ hold, the logarithm in Proposition~\ref{prop:finite} satisfies
\begin{equation}
\begin{aligned}
\Lambda
&\ge\frac L2+\frac12\log L-\log(32\sqrt2\,b)\\
&\ge\frac L4.
\end{aligned}
\label{eq:lambda-choice}
\end{equation}
The second inequality holds because $L/4-\log b\ge4$ and $(\log L)/2\ge\log4$ imply that the first lower bound exceeds $L/4$ by at least $4-(7/2)\log2>0$.

Equations \eqref{eq:probability}, \eqref{eq:kl-choice}, and \eqref{eq:lambda-choice} imply
\begin{equation}
q\le\frac14+\frac{4\log2}{L}
\le\frac{1+\log2}{4}<\frac12.
\label{eq:half}
\end{equation}
Therefore, \eqref{eq:hit-regret} gives
\begin{equation}
R_T(\pi,\calE_0)\ge\frac{\varepsilon n}{2}
=\frac1{32}\sqrt{mnL}.
\label{eq:main-n}
\end{equation}

Since $n\ge2$ holds, the floor in \eqref{eq:parameters} gives $C/(2\Delta)\le n\le C/\Delta$. In addition, $C/\Delta<n+1\le3n/2$ and $T/n\ge e^{16}$ imply $T\Delta/C>1$. It follows that
\begin{equation}
n\log(T/n)\ge\frac C{2\Delta}\log(T\Delta/C),
\label{eq:floor}
\end{equation}
which proves the second inequality in \eqref{eq:main-lower}.

Finally, $C<\Delta(n+1)\le3\Delta n/2$ and $T\ge e^{16}n>3n$ yield $C<\Delta T/2\le(\Delta-\varepsilon)T$. Lemma~\ref{lem:identity} therefore proves that the smallest corruption level of $\calE_0$ is $C$. Every parameter in the construction depends only on $K,T,\Delta,C$, not on the choice of $\pi$.
\end{proof}

\subsection{Proof of Theorem~\ref{thm:unequal}}
\label{app:unequal}

\begin{proof}
Let $\Delta_1=0$, $\Delta_{\max}=\max_{j\ne1}\Delta_j$, and $r=\bar\Delta/\Delta_{\min}$. Since $\bar\Delta$ is the harmonic mean of the positive gap parameters, we have $r\ge1$. Set $\theta=\sqrt{Sh/C}/16$. The assumption $C\ge Sh/64$ gives $0<\theta\le1/2$. Also, $S\ge4m$ and $h\ge16$ imply $C\ge m\ge2\Delta_{\max}$. From $h\ge16+4\log(br)$ and $b,r\ge1$, we obtain $C/(T\Delta_{\min})=r e^{-h}\le e^{-16}$.

Let $W_t=\sum_{s=1}^t\Delta_{I_s}$ with $W_0=0$. Define
\begin{equation}
u(w)=\min\{C,(1-\theta)w\},\qquad
g_i(w)=\Delta_i-u(w+\Delta_i)+u(w).
\end{equation}
Given the past, $\calE_0$ draws independent Bernoulli losses with conditional means $1/2+g_i(W_{t-1})$. Since an increment of $u$ over an interval of length $\Delta_i$ lies between zero and $(1-\theta)\Delta_i$, we have $\theta\Delta_i\le g_i(w)\le\Delta_i$. Thus arm $1$ is the unique conditionally optimal arm in every round. Summing the conditional gaps and telescoping the increments gives
\begin{equation}
R_T(\pi,\calE_0)=\E_P[W_T-u(W_T)]
\ge\max\{\theta\E_P[W_T],\,\E_P[W_T]-C\},
\label{eq:unequal-identity}
\end{equation}
where $P$ denotes the law of the observed history of the given policy under $\calE_0$. The second lower bound gives the self-bounding constraint for every policy. Under the policy that always selects an arm with gap parameter $\Delta_{\max}$, we have $W_T=T\Delta_{\max}$, and $C\le e^{-16}T\Delta_{\min}\le(1-\theta)T\Delta_{\max}$ gives $u(W_T)=C$. Hence the smallest corruption level for this assignment of the gap parameters is $C$. The other assignments do not allow a smaller one. If arm $1$ keeps the gap parameter zero and the others are permuted to $\Delta'_j$, then some $j>1$ satisfies $\Delta'_j\ge\Delta_j$, and the policy that always selects this arm has regret $T\Delta_j-C$, so the corruption level is at least $C+T(\Delta'_j-\Delta_j)\ge C$. If another arm has the gap parameter zero, then the policy that always selects arm $1$ has zero regret, so the corruption level is at least $T\Delta_{\min}>C$.

Let $\sigma=\min\{T,\inf\{t\ge1:W_t\ge C/2\}\}$, with $\inf\varnothing=+\infty$. For $t\le\sigma$, we have $W_{t-1}<C/2$ and $W_{t-1}+\Delta_i\le C/2+\Delta_{\max}\le C$. Consequently, we have $g_i(W_{t-1})=\theta\Delta_i$ up to and including round $\sigma$. The same bound on the final increment gives $W_\sigma\le C$. For $j\ne1$, let $Q_j$ be the law of the observed history of this policy under the alternative environment in the stochastic regime with Bernoulli losses of means $1/2+\theta\Delta_i$ for $i\ne j$ and $1/2-\theta\Delta_j$ for $i=j$. Through round $\sigma$, the conditional distribution of $Y_t$ given the past and $I_t$ differs between $P$ and $Q_j$ only when $I_t=j$. The calculation in Appendix~\ref{app:likelihood} and the bound \eqref{eq:d} give
\begin{equation}
\begin{aligned}
\sum_{j\ne1}\frac{\KL(P_\sigma,Q_{j,\sigma})}{\Delta_j}
&=\sum_{j\ne1}\frac{d_{\theta\Delta_j}}{\Delta_j}\E_P[N_j(\sigma)]\\
&\le16\theta^2\E_P[W_\sigma]
\le16\theta^2 C=\frac{Sh}{16}.
\end{aligned}
\label{eq:unequal-kl}
\end{equation}

The event $A=\{W_\sigma<C/2\}=\{W_T<C/2\}$ is determined by the history through round $\sigma$. On $A$, we have $N_j(T)<C/(2\Delta_j)$. Every selection other than $j$ incurs regret at least $\theta\Delta_j$ under $Q_j$. For $\pi\in\calA_b(K,T)$, the regret under $Q_j$ is at most $B=b\sqrt{KT}$, so we have
\begin{equation}
Q_j(A)\le\frac{B}{\theta\Delta_j(T-C/(2\Delta_j))}
\le\frac{2B}{\theta\Delta_{\min}T}.
\end{equation}
The last inequality follows from $C\le T\Delta_{\min}$. Set $\Lambda=\log(\theta\Delta_{\min}T/(2B))$. Using $S=m/\bar\Delta$ and $K/m\le2$, we obtain
\begin{equation}
\Lambda\ge\frac h2+\frac12\log h-\log(32\sqrt2\,br)\ge\frac h4.
\end{equation}
Indeed, we have $h/4-\log(br)\ge4$ and $(\log h)/2\ge\log4$.

With $q=P(A)$, the data processing inequality and \eqref{eq:entropy} give $\KL(P_\sigma,Q_{j,\sigma})\ge q\Lambda-\log2$ for every $j\ne1$. Multiplying by $1/\Delta_j$, summing over $j$, and applying \eqref{eq:unequal-kl} yield
\begin{equation}
S(q\Lambda-\log2)\le\frac{Sh}{16},\qquad
q\le\frac14+\frac{4\log2}{h}<\frac12.
\end{equation}
On $A^c$, we have $W_T\ge C/2$. It follows from \eqref{eq:unequal-identity} that $R_T(\pi,\calE_0)\ge\theta C(1-q)/2\ge\sqrt{CSh}/64$. The environment $\calE_0$ depends only on the gap parameters, $C$, and $T$, so the bound holds on the same environment for all policies in $\calA_b(K,T)$.
\end{proof}

\section{Additional Results for Section~\ref{sec:testing}}
\label{app:guarantees}

We compare the corruption level of $\calE_0$ with the total amount of corruption, and then show that consistency does not imply the lower bounds in Theorems~\ref{thm:main} and~\ref{thm:unequal}.

\subsection{Corruption Level and Total Amount of Corruption}
\label{app:slack}

On every history of $\calE_0$, the sum over the selected arms of the gap parameter minus the conditional gap satisfies
\begin{equation}
\sum_{t=1}^T(\Delta-g(M_{t-1}))\mathbbm{1}\sqb{I_t\ne1}
=u(M_T)\le C.
\label{eq:selected-deficit}
\end{equation}
Only the selected arms contribute to \eqref{eq:selected-deficit}, whereas the amount of corruption in a round is the maximum absolute change in any arm's loss.

Consider the policy that always selects arm $1$, and suppose the parameters satisfy the assumptions of Theorem~\ref{thm:main}. Then, we have $M_t=0$ and $g(M_t)=\varepsilon$ at every round. Suppose one couples the generated loss vectors to a sequence $(\bar\ell_t)_{t=1}^T$ with expected gap $\Delta$, so that for some $i\ne1$ we have $\E[\bar\ell_{t,i}-\bar\ell_{t,1}]=\Delta$ in every round. For each $t$, we obtain
\begin{equation}
\begin{aligned}
\Delta-\varepsilon
&=\E[(\bar\ell_{t,i}-\ell_{t,i})
-(\bar\ell_{t,1}-\ell_{t,1})]\\
&\le2\E[\norm{\bar\ell_t-\ell_t}_\infty].
\end{aligned}
\label{eq:coupling}
\end{equation}
Consequently,
\begin{equation}
\Exp{\sum_{t=1}^T\norm{\bar\ell_t-\ell_t}_\infty}
\ge\frac{(\Delta-\varepsilon)T}{2}.
\label{eq:norm-budget}
\end{equation}
Under the conditions of Theorem~\ref{thm:main}, we have $\varepsilon\le\Delta/2$, $C<3\Delta n/2$, and $T/n\ge e^{16}$, so the right-hand side of \eqref{eq:norm-budget} is larger than $C$. The expected total amount of corruption in any such coupling is therefore larger than the smallest corruption level $C$ of $\calE_0$. If an arm $j\ne1$ is instead optimal in the stochastic environment and arm $1$ has gap at least $\Delta$, then the mean loss difference between arms $1$ and $j$ must change by at least $\Delta+\varepsilon$ in every round, so the same bound holds.

\subsection{Consistent Policies on a Single Environment}
\label{app:pointwise-consistency}

For any fixed number of rounds $T_0$, replacing $\pi_{T_0}$ by any other policy does not affect consistency, so restricting the infimum to consistent families does not change the minimax regret at $T=T_0$. Moreover, a consistent family can have small regret on $\calE_0$ for all large $T$. In Theorems~\ref{thm:main} and~\ref{thm:unequal}, arm $1$ is conditionally optimal in every round of $\calE_0$, so the following family with $i_0=1$ has regret $O((\log T)^3)$ on both environments. For $C=T^\alpha$ with $0<\alpha<1$ and fixed $K$ and gap parameters, this is $o(\sqrt{CSh})$.

\begin{proposition}[Consistent policies with regret $O((\log T)^3)$ when a given arm is conditionally optimal]
\label{prop:pointwise-default}
Fix $K\ge2$ and an arm $i_0$. There is a consistent family of policies with regret $O((\log T)^3)$ uniformly over nonanticipating environments in which $i_0$ has the smallest conditional mean loss at every round. For $i_0=1$ on $\calE_0$ of Theorem~\ref{thm:main}, its regret tends to zero whenever $n/(L(\log T)^6)\to\infty$ holds. In particular, this holds for both sequences $C_T$ in Corollary~\ref{cor:poly} with fixed $K$ and $\Delta$.
\end{proposition}

\begin{proof}
For all sufficiently large $T$, let $q=\lceil(\log T)^3\rceil\le T$ and $\tau=(\log T)^{-1/2}$. For the remaining finitely many values of $T$, the policy is arbitrary. In each of the first $q$ rounds, the policy selects an arm independently and uniformly from the $K$ arms. It then estimates the mean loss of each arm $i$ by $\widehat\mu_i=(K/q)\sum_{t=1}^qY_t\mathbbm{1}\sqb{I_t=i}$. In the remaining rounds, it selects $i_0$ if $\widehat\mu_{i_0}\le\min_i\widehat\mu_i+\tau$ holds, and otherwise an arm minimizing $\widehat\mu_i$, with ties broken by the arm index.

On any fixed environment in $\calB_K$ with a suboptimal arm, let $\mu_i$ be the mean loss of arm $i$ and $\delta>0$ the smallest positive gap. When $\max_i|\widehat\mu_i-\mu_i|\le\delta/8$ and $\tau<\delta/2$ hold, the selected arm after round $q$ is optimal. By Hoeffding's inequality, the probability of the event $\max_i|\widehat\mu_i-\mu_i|>\delta/8$ is at most $2K\exp(-q\delta^2/(32K^2))$. Thus, we have $R_T(\pi_T,\nu)\le q+o(1)$. If all arms are optimal, the regret is zero. These bounds prove consistency.

Now suppose $i_0$ minimizes the conditional mean loss at every round. For $j\ne i_0$, the variables $Z_{t,j}=K Y_t(\mathbbm{1}\sqb{I_t=i_0}-\mathbbm{1}\sqb{I_t=j})$ take values in $[-K,K]$ and have nonpositive conditional mean during the first $q$ rounds, because the arms are selected uniformly and the environment is nonanticipating. Applying Hoeffding's lemma conditionally at each round and taking a union bound over $j\ne i_0$ gives
\begin{equation*}
\Pr\p{\widehat\mu_{i_0}-\min_i\widehat\mu_i>\tau}
\le (K-1)\exp\p{-\frac{q\tau^2}{2K^2}}.
\end{equation*}
For fixed $K$, this probability is $o(1/T)$. Since $i_0$ is a best fixed arm, the regret is the sum of the expected conditional gaps. The first $q$ rounds contribute at most $q$, and the remaining rounds contribute $o(1)$ uniformly over these environments.

On $\calE_0$ of Theorem~\ref{thm:main}, the first $n$ selections of arms other than $1$ incur conditional gap $\varepsilon=\sqrt{mL/n}/16$. Thus, when $q\le n$ and $i_0=1$ hold, the first $q$ rounds contribute exactly $(m/K)q\varepsilon$ to the regret. If $n/(L(\log T)^6)\to\infty$ holds, then $q\le n$ holds for all sufficiently large $T$, and $q\varepsilon\to0$. For $C=T^\alpha$ with $0<\alpha<1$, we have $n\sim T^\alpha/\Delta$ and $L=O(\log T)$. For $C=\Delta T/\log T$, we have $n\sim T/\log T$ and $L\sim\log\log T$. Both choices satisfy the condition.
\end{proof}

\section{Proofs for Section~\ref{sec:upper}}
\label{app:adaptive-matching}

We prove Corollaries~\ref{cor:matching}, \ref{cor:all-slack}, and~\ref{cor:poly} and Theorem~\ref{thm:oblivious-rate} in this order.

\subsection{Proof of Corollary~\ref{cor:matching}}
\label{app:matching-proof}

\begin{proof}
The first inequality in \eqref{eq:matching} is Theorem~\ref{thm:unrestricted}. For the second, let $x=C/S$. We have $x\ge h/64$ and $h\ge15$, so $\log(T\bar\Delta/S)=h+\log x>0$. First suppose $x\ge1+h+\log x$. The condition $C\le T\bar\Delta$ required in \eqref{eq:known-upper} follows from $h>0$. Since $x\ge1$ holds, we have $h\le h+\log x\le x$. It follows that $Sh\le D$ and
\begin{equation}
\begin{aligned}
\sqrt{CS}(\sqrt h+5)&\le6D,\\
S(h+\sqrt{2h}+2)&\le5Sh\le5D.
\end{aligned}
\label{eq:upper-simplify}
\end{equation}
Combining these inequalities with $J_T\le D$ proves that the worst-case regret of $\pi_{\mathrm{RV}}$ over $\calS_{K,T}(\bm{\Delta},C)$ is at most $12D$.

Now suppose $x<1+h+\log x$. Since $T(K-1)/S^2=T\bar\Delta/S$ holds, equation~(6) of \citet[Theorem~3]{Masoudian2021} bounds the same worst-case regret by $S(h+\log x+6+x)+J_T$. The function $f(x)=(h+\log x+6+x)/\sqrt{xh}$ satisfies $S(h+\log x+6+x)=f(x)D$, and its derivative has the sign of $x-h-\log x-4$, which is negative here. The inequality $y<1+h+\log y$ holds for $y=h/64$ and $y=x$, and hence for every $y\in[h/64,x]$ because $y-\log y$ is convex. Therefore, we have
\begin{equation*}
f(x)\le f(h/64)=8\p{1+\frac1{64}+\frac{6+\log(h/64)}{h}}<11,
\end{equation*}
where the last inequality holds because $(6+\log(h/64))/h$ is decreasing for $h\ge15$. With $J_T\le D$, the bound is again at most $12D$.
\end{proof}

\subsection{Proof of Corollary~\ref{cor:all-slack}}
\label{app:all-slack}

\begin{proof}
Fix $K$ and $\bm{\Delta}$ as in the statement, label the arm with zero gap parameter as arm $1$, and let $B=\sqrt{KT}$. For the upper bounds, we use Tsallis-INF with RV estimators and the bounds on its regret from \citet[Theorem~3, equations (6) and (7)]{Masoudian2021} and \citet[Theorem~1]{Zimmert2021tsallisinf}.

For a lower bound valid at every $C$, let $P$ be the law of the observed history on the environment in $\calB_K$ with independent Bernoulli losses of mean $1/2$ at arm $1$ and $1/2+\Delta_j$ at $j>1$. This environment satisfies the self-bounding constraint with $C=0$. Let $Q_j$ be the law when only the mean of arm $j$ changes to $1/2-\Delta_j$. This alternative also satisfies the constraint with $C=0$ after exchanging the gap parameters of arms $1$ and $j$. Fix any policy. If its regret on any of these $K$ environments exceeds $B$, this regret is $\Omega(S\log T)$ for large $T$. Otherwise, its regret is at least $\Delta_j\E_P[N_j(T)]$ under $P$ and at least $\Delta_j\E_{Q_j}[T-N_j(T)]$ on the alternative. Thus for $A_j=\{N_j(T)\le T/2\}$ we have $P(A_j)\ge1-2B/(\Delta_j T)$ and $Q_j(A_j)\le2B/(\Delta_j T)$. By the calculation of Appendix~\ref{app:likelihood} for $T$ rounds and the data processing inequality applied to $\mathbbm{1}\sqb{A_j}$, we obtain
\begin{align*}
d_{\Delta_j}\E_P[N_j(T)]
&\ge P(A_j)\log(1/Q_j(A_j))-\log 2\\
&\ge (1/2-o(1))\log T .
\end{align*}
The $o(1)$ term is uniform over the policies and the finitely many arms. Since $d_{\Delta_j}\le16\Delta_j^2$ holds by \eqref{eq:d}, summing these lower bounds on $\Delta_j\E_P[N_j(T)]$ over $j$ gives $\Omega(S\log T)$.

Choose constants $c_1>\max\{S,(28K)^2/S\}$ and $0<c<\exp(-15-2\log(\bar\Delta/\Delta_{\min}))$. For $0\le C\le c_1\log T$, equation (6) of \citet[Theorem~3]{Masoudian2021} gives the upper bound $S(\log(Tm/S^2)+6)+J_T+C=O(\log T)$. On this interval $F_T(C)$ is of order $\log T$ uniformly, since $C\log_+(T\bar\Delta/C)$ increases with $C$ and is $O((\log T)^2)$ at $C=c_1\log T$.

Next suppose $c_1\log T\le C\le cT\bar\Delta$, and let $h=\log(T\bar\Delta/C)$ and $D(C)=\sqrt{CSh}$. Throughout this interval, $h\ge-\log c$ and $h\le\log T$ for all sufficiently large $T$. Our choice of $c_1$ gives $C\ge Sh/64$. Further, $D(C)$ is increasing on this interval, and we have $D(c_1\log T)/\log T\to\sqrt{c_1S}>28K$. Thus, $D(C)\ge J_T$ holds for all sufficiently large $T$. Corollary~\ref{cor:matching} therefore gives lower and upper bounds of order $D(C)$. On this interval $S\log T=O(D(C))$ and $D(C)^2=mT h e^{-h}\le mT/e$, so $\min\{\sqrt{KT},F_T(C)\}$ has the same order.

For $C\ge cT\bar\Delta$, the environment class contains the class at $cT\bar\Delta$, where the lower bound has order $\sqrt T$. Since $F_T(C)\ge\sqrt{cT\bar\Delta S}$ holds, \eqref{eq:known-adversarial} completes the upper bound. The thresholds on $T$ are independent of $C$.
\end{proof}

\subsection{Proof of Corollary~\ref{cor:poly}}
\label{app:asymptotic-proof}

\begin{proof}
Both choices satisfy $\log T=o(C_T)$ and $C_T=o(T\Delta)$, so Corollary~\ref{cor:all-slack} gives the rate $\Theta(\sqrt{C_T S\log(T\Delta/C_T)})$. The logarithm equals $(1-\alpha)\log T+\log\Delta$ for $C_T=T^\alpha$ and $\log\log T$ for $C_T=\Delta T/\log T$, giving \eqref{eq:polynomial}.
\end{proof}

\subsection{Auxiliary Results for Theorem~\ref{thm:oblivious-rate}}
\label{app:signed-gap}

When $i^*$ is a best fixed arm, the self-bounding constraint requires the expected sum of the gap parameters of the selected arms to exceed the expected sum of their conditional gaps by at most $C$. The conditional gaps can therefore be smaller than the gap parameters in some rounds by a total larger than $C$ if they are larger in other rounds. We first bound the regret of Tsallis-INF with RV estimators in terms of $\Gamma=\E\sum_t\max_i\{\Delta_i-g_{t,i}\}$ from Section~\ref{sec:oblivious}. In Appendix~\ref{app:mask}, we then bound $\Gamma$ in terms of $C$ and the regret by comparing two policies that use the same pairs of arms and losses in their updates. When the loss vectors are independent across rounds, their means determine $\Gamma$.

In an oblivious environment, let $\xi_1,\ldots,\xi_T$ be independent Bernoulli variables of mean $q\in(0,1]$, independent of the loss matrix and of the random draws used to sample arms. Run Tsallis-INF with RV estimators and learning rate $\eta_t=4/\sqrt t$ on the losses $\ell'_t=\xi_t\ell_t$. Given the pairs $H'_{t-1}=((I'_s,\ell'_{s,I'_s}))_{s<t}$ used in the past updates, the algorithm computes a distribution $w_t$ and draws an arm $I'_t$ from it. For $q=1$, we have $\ell'_t=\ell_t$. Let $\bm{\Delta}$ have its zero at $i^*$ and all other entries in $(0,1/4]$, and let $m=K-1$ and $\delta=\min_{i\ne i^*}\Delta_i$. Define
\begin{equation}
 g_{t,i}=\E[\ell_{t,i}-\ell_{t,i^*}\mid H'_{t-1}],\qquad
 d_t=\max_i\{\Delta_i-g_{t,i}\},\qquad
 \Gamma=\E\sum_{t=1}^T d_t,\qquad
 R=\E\sum_{t=1}^T g_{t,I'_t}.
 \label{eq:signed-gap-notation}
\end{equation}
Here $R$ is the expected sum of $\ell_{t,I'_t}-\ell_{t,i^*}$, and the conditional gaps $g_{t,i}$ may be negative. Let $\kappa=15+14K$ and
\begin{equation*}
 c_1=\kappa+\frac{2\sqrt{mK}}{q\delta}\p{2\kappa+10\sqrt m+\frac{q\delta}{\sqrt K}},\qquad
 c_2=\frac{10\sqrt{5mK}}{\delta}.
\end{equation*}
For fixed $K$, $\bm{\Delta}$, and $q$, a bound of the same order also follows from \citet[Theorem~1]{Anonymous2026logarithmfree} with gap parameters $q\Delta_i$, applied to the environment that draws $\ell'_t$ in each round from its conditional distribution given $H'_{t-1}$. We give a self-contained proof with explicit constants.

\begin{lemma}
\label{lem:signed-gap}
We have
\begin{equation}
 qR\le c_1\log(eT)+c_2\sqrt\Gamma.
 \label{eq:signed-gap}
\end{equation}
\end{lemma}

\begin{proof}
Let $\E_t[\cdot]=\E[\cdot\mid H'_{t-1}]$, $p_t=1-w_{t,i^*}$, and $s_t=\sum_{i\ne i^*}\sqrt{w_{t,i}}$, so that $\sqrt{p_t}\le s_t\le\sqrt{mp_t}$. Since $g_{t,i^*}=0$ and $\Delta_i\le1/4$ hold and the losses lie in $[0,1]$, we have $0\le d_t\le5/4$. Given $H'_{t-1}$, the draw $I'_t$ is independent of $\ell'_t$, and $\E_t[\ell'_t]=q\E_t[\ell_t]$. Thus, we have $\E_t[\ell'_{t,I'_t}-\ell'_{t,i^*}]=q\sum_iw_{t,i}g_{t,i}$ and $R=\E\sum_t\sum_iw_{t,i}g_{t,i}$.

Let $h(w)=\sum_i\sqrt{w_i}-1$, which is nonnegative on the probability simplex $\mathcal P_K=\{w\in[0,1]^K:\sum_i w_i=1\}$ and zero at its vertices. For $a\ge0$ and $L\in\mathbb R^K$, let $P_a(L)=\max_{w\in\mathcal P_K}\{L_{i^*}-\langle w,L\rangle+\sqrt a\,h(w)\}$. Choosing $w$ to be the unit vector at $i^*$ gives $P_a(L)\ge0$.

Let $\widehat\ell_t$ be the reduced-variance estimate of $\ell'_t$ with $\beta_{t,i}=\mathbbm{1}\sqb{w_{t,i}\ge16/t}/2$, namely $\widehat\ell_{t,i}=\beta_{t,i}+\mathbbm{1}\sqb{I'_t=i}(\ell'_{t,I'_t}-\beta_{t,i})/w_{t,i}$, and let $\widehat L_0=0$ and $\widehat L_t=\sum_{r\le t}\widehat\ell_r$. Then, $w_t$ maximizes $-\langle w,\widehat L_{t-1}\rangle+\sqrt t\,h(w)$ over $\mathcal P_K$, and $\E_t[\widehat\ell_t]=\E_t[\ell'_t]$. Define $U_t=P_{t-1}(\widehat L_{t-1})$ and $V_t=P_t(\widehat L_{t-1})$. Then, we have $U_1=0$, $U_{t+1}=P_t(\widehat L_t)$, and, evaluating both problems at $w_t$,
\begin{equation*}
 0\le V_t-U_t\le(\sqrt t-\sqrt{t-1})h(w_t)\le s_t/\sqrt t.
\end{equation*}
The first-order conditions give a scalar $\lambda_t$ with $\widehat L_{t-1,i}=\sqrt t/(2\sqrt{w_{t,i}})-\lambda_t$ for every $i$, and all coordinates of $w_t$ are positive. Substituting them into $V_t$ gives
\begin{equation*}
 V_t=\frac{\sqrt t}{2}\p{\frac1{\sqrt{w_{t,i^*}}}+\sum_i\sqrt{w_{t,i}}-2}
 =\frac{\sqrt t}{2}\p{s_t+\frac{(1-\sqrt{w_{t,i^*}})^2}{\sqrt{w_{t,i^*}}}}.
\end{equation*}
For $t\ge4$, this gives $U_t\ge V_t-s_t/\sqrt t\ge(1/2-1/t)\sqrt t\,s_t\ge\sqrt{tp_t}/4$. If $p_t\le1/2$ holds, then $(1-\sqrt{1-p_t})^2/\sqrt{1-p_t}=p_t^2/(\sqrt{1-p_t}(1+\sqrt{1-p_t})^2)\le\sqrt2\,p_t^2\le\sqrt{p_t}$ holds, so we have $U_t\le V_t\le\sqrt{Ktp_t}$.

Let $Z_t=U_{t+1}-V_t-\widehat\ell_{t,i^*}+\langle w_t,\widehat\ell_t\rangle$. By the definition of $P_t$, we have
\begin{equation*}
 Z_t=\max_{v\in\mathcal P_K}\big\{\sqrt t\,(h(v)-h(w_t))-\langle v-w_t,\widehat L_{t-1}+\widehat\ell_t\rangle\big\}\ge0.
\end{equation*}
For $t<16$, all $\beta_{t,i}$ are zero and $\widehat\ell_t\ge0$ holds, so the optimality of $w_t$ for $-\langle w,\widehat L_{t-1}\rangle+\sqrt t\,h(w)$ gives $Z_t\le\langle w_t,\widehat\ell_t\rangle=\ell'_{t,I'_t}\le1$. Now let $t\ge16$, and let $w_i=w_{t,i}$, $\beta_i=\beta_{t,i}$, $y=\ell'_{t,I'_t}$, $a_i=\sqrt t/(2\sqrt{w_i})$, and $z_i=\widehat\ell_{t,i}-y$. Since the coordinates of $v-w_t$ sum to zero, adding $\lambda_t-y$ to each coefficient $\widehat L_{t-1,i}+\widehat\ell_{t,i}$ leaves the objective unchanged and gives $a_i+z_i$. Dropping the constraint $\sum_iv_i=1$ gives
\begin{equation*}
 Z_t\le\sum_i\p{\max_{x\ge0}\{\sqrt t\sqrt x-(a_i+z_i)x\}-\sqrt t\sqrt{w_i}+(a_i+z_i)w_i}.
\end{equation*}
We have $z_i\ge-a_i/2$. Indeed, if $I'_t\ne i$ holds, then we have $z_i\ge-1\ge-a_i/2$ because $a_i\ge\sqrt t/2\ge2$ holds. If $I'_t=i$ and $\beta_i=0$ hold, then we have $z_i\ge0$. Otherwise, we have $w_i\ge16/t$ and $z_i=(y-\beta_i)(1/w_i-1)\ge-1/(2w_i)\ge-a_i/2$. Each maximum equals $t/(4(a_i+z_i))$, and we have $w_i=t/(4a_i^2)$, so each summand equals $w_iz_i^2/(a_i+z_i)$. Since $1/(a_i+z_i)\le1/a_i+2|z_i|/a_i^2$ holds, we obtain
\begin{equation*}
 Z_t\le\sum_i\p{\frac{2w_i^{3/2}z_i^2}{\sqrt t}+\frac{8w_i^2|z_i|^3}{t}}.
\end{equation*}
Here, we have $z_i=(y-\beta_i)(\mathbbm{1}\sqb{I'_t=i}/w_i-1)$ and $(y-\beta_i)^2\le1/4+3\,\mathbbm{1}\sqb{w_i<16/t}/4$. Distinguishing $I'_t=i$ from $I'_t\ne i$ gives $\E_t[z_i^2]\le(1/4+3\,\mathbbm{1}\sqb{w_i<16/t}/4)(1-w_i)/w_i$ and $w_i^2\E_t|z_i|^3\le(1-w_i)^3+w_i^2(1-w_i)\le1$. Using $\sqrt{w_i}<4/\sqrt t$ when $w_i<16/t$, we obtain
\begin{equation*}
 \E_t[Z_t]\le\frac1{2\sqrt t}\sum_i\sqrt{w_i}(1-w_i)+\frac{14K}{t}\le\frac{s_t}{\sqrt t}+\frac{14K}{t},
\end{equation*}
since the term for $i^*$ is at most $p_t\le s_t$ and the other terms sum to at most $s_t$.

Let $b_t=\mathbbm{1}\sqb{t<16}+14K/t$, which satisfies $\sum_{t\le T}b_t\le\kappa\log(eT)$. Since $U_{t+1}-U_t=Z_t+V_t-U_t+\widehat\ell_{t,i^*}-\langle w_t,\widehat\ell_t\rangle$ holds, the preceding bounds give
\begin{equation}
 \E_t[U_{t+1}-U_t]\le b_t+\frac{2s_t}{\sqrt t}-q\sum_iw_{t,i}g_{t,i}.
 \label{eq:signed-gap-drift}
\end{equation}
Summing \eqref{eq:signed-gap-drift} with $U_1=0$ and $U_{T+1}\ge0$ gives
\begin{equation}
 qR\le2\E\sum_{t=1}^T\frac{s_t}{\sqrt t}+\kappa\log(eT).
 \label{eq:signed-gap-stability}
\end{equation}
For $i\ne i^*$, the definition of $d_t$ gives $g_{t,i}\ge\Delta_i-d_t\ge\delta-d_t$. Thus, we have $\sum_iw_{t,i}g_{t,i}\ge(\delta-d_t)p_t$.

To bound the sum in \eqref{eq:signed-gap-stability}, we apply a concave function to $U_t$. For $u\ge0$, let $F_t(u)=\log(1+u)+u/\sqrt t$ and $\alpha_t=F_t'(U_t)=1/(1+U_t)+1/\sqrt t$. Each $F_t$ is increasing and concave, $F_{t+1}\le F_t$, and $U_t$ is a function of $H'_{t-1}$. By concavity and \eqref{eq:signed-gap-drift}, we have
\begin{equation*}
 \E_t[F_{t+1}(U_{t+1})-F_t(U_t)]
 \le\alpha_t\E_t[U_{t+1}-U_t]
 \le\alpha_tb_t+\frac{2\alpha_ts_t}{\sqrt t}-q\delta\alpha_tp_t+qd_t\alpha_tp_t.
\end{equation*}
Let $x_t=\sqrt{tp_t}$. For $t\ge4$, the lower bound on $U_t$ gives $x_t/(1+U_t)\le4$, and for $t<4$ this follows from $x_t\le\sqrt3$. Hence, we have $\alpha_t\le2$ and $\alpha_tx_t\le5$, which give $\alpha_ts_t/\sqrt t\le\sqrt m\,\alpha_tx_t/t\le5\sqrt m/t$ and $\alpha_tp_t=\alpha_tx_t\sqrt{p_t/t}\le5/\sqrt t$. If $p_t\le1/2$ holds, then $U_t\le\sqrt K\,x_t$ gives $\alpha_t\ge1/(\sqrt K(1+x_t))$. If $p_t>1/2$ holds, then we have $\sqrt K\,x_t\ge\sqrt t$, and $\alpha_t\ge1/\sqrt t$ gives the same bound. Since $x^2/(1+x)\ge x-1$ holds for $x\ge0$, we obtain $\alpha_tp_t\ge(\sqrt{p_t/t}-1/t)/\sqrt K$ in both cases. Therefore, we have
\begin{equation}
 \E_t[F_{t+1}(U_{t+1})-F_t(U_t)]
 \le2b_t+\frac{10\sqrt m+q\delta/\sqrt K}{t}-\frac{q\delta}{\sqrt K}\sqrt{\frac{p_t}{t}}+\frac{5qd_t}{\sqrt t}.
 \label{eq:signed-gap-concave}
\end{equation}

Let $A_t=\sum_{r\le t}d_r\le5t/4$, with $A_0=0$. On every realization, we have $d_t/\sqrt t=(\sqrt{A_t}+\sqrt{A_{t-1}})(\sqrt{A_t}-\sqrt{A_{t-1}})/\sqrt t\le\sqrt5(\sqrt{A_t}-\sqrt{A_{t-1}})$. Summing and applying Jensen's inequality gives $\E\sum_td_t/\sqrt t\le\sqrt{5\Gamma}$. Summing \eqref{eq:signed-gap-concave} with $F_1(U_1)=0$ and $F_{T+1}(U_{T+1})\ge0$ then gives
\begin{equation*}
 \E\sum_{t=1}^T\sqrt{\frac{p_t}{t}}
 \le\frac{\sqrt K}{q\delta}\p{\p{2\kappa+10\sqrt m+\frac{q\delta}{\sqrt K}}\log(eT)+5q\sqrt{5\Gamma}}.
\end{equation*}
Substituting this bound and $s_t\le\sqrt{mp_t}$ into \eqref{eq:signed-gap-stability} proves \eqref{eq:signed-gap}.
\end{proof}

For oblivious losses, let $\mu_{t,i}=\E[\ell_{t,i}]$. Any arm minimizing $\sum_t\mu_{t,i}$ is a best fixed arm under every policy. Fix an assignment of the gap parameters, with $\Delta_{i^*}=0$ and $\Delta_i>0$ for $i\ne i^*$, and let $\Delta_{\min}=\min_{i\ne i^*}\Delta_i$. Choose any $j\in\arg\min_i\sum_{t=1}^T\mu_{t,i}$ and define
\begin{equation}
 C_\mu=\sum_{t=1}^T\max_i\{\Delta_i-\mu_{t,i}+\mu_{t,j}\}.
 \label{eq:oblivious-mean-slack}
\end{equation}

\begin{proposition}[Corruption levels for a fixed assignment of gap parameters]
\label{prop:oblivious-slack}
For every oblivious environment, a corruption level $C$ for which the self-bounding constraint holds for all policies satisfies $C\ge C_\mu\ge T\Delta_j$. In particular, if $C<T\Delta_{\min}$ holds, then $i^*$ is the unique best fixed arm. If the loss vectors are independent across rounds, then $C_\mu$ is the smallest corruption level for which the self-bounding constraint holds for all policies under this assignment.
\end{proposition}

\begin{proof}
For any policy with a predetermined action sequence $(a_t)_{t=1}^T$, the difference $\E[\sum_t\Delta_{I_t}]-R_T$ equals $\sum_t(\Delta_{a_t}-\mu_{t,a_t}+\mu_{t,j})$. Maximizing separately at each round gives $C_\mu$. For the constant action $j$, this difference is $T\Delta_j$. Under independence across rounds, $I_t$ is independent of $\ell_t$, so this difference for every policy equals $\E[\sum_t(\Delta_{I_t}-\mu_{t,I_t}+\mu_{t,j})]$. Each summand is bounded by the maximum at the same round in \eqref{eq:oblivious-mean-slack}. The predetermined sequence attaining the maxima proves equality.
\end{proof}

\subsection{Proof of Theorem~\ref{thm:oblivious-rate}}
\label{app:mask}

\begin{proof}
We prove the upper bound and then the lower bound.

\paragraph{The upper bound.}
Fix $q\in(0,1)$. The policy selects the arm $I'_t$ drawn by Tsallis-INF with RV estimators, incurs $\ell_{t,I'_t}$, and uses the pair $(I'_t,\xi_t\ell_{t,I'_t})$ in the update, also when $\xi_t=0$ holds. The decision-maker draws $\xi_t$ independently of the past, the current losses, and the random draw used to select the arm. For oblivious losses, $\xi_1,\ldots,\xi_T$ are independent of the entire loss matrix.

By independence of $\xi_t$ from $I'_t$ and $\ell_t$, the expected regret relative to any fixed arm $j$ under the losses $\ell'_t$ equals $q$ times that under the losses $\ell_t$. Both expectations refer to the same interaction, so the identity also holds after maximizing over $j$.

The losses $\ell'_t$ are nonanticipating because the current draw $I'_t$ is independent of $\ell_t$ and $\xi_t$ given the past. Thus \eqref{eq:known-adversarial} bounds the pseudo-regret of the policy by $(2\sqrt{KT}+10K\log T+16)/q$, which is $O(\sqrt{KT})$.

Now fix an oblivious environment and an assignment of gap parameters for which the self-bounding constraint holds for every policy. Suppose first that $C<T\Delta_{\min}$ holds. By Proposition~\ref{prop:oblivious-slack}, $i^*$ is the unique best fixed arm. In the notation of \eqref{eq:signed-gap-notation}, $R$ is therefore the pseudo-regret of the policy. Let $N=\E\sum_t\Delta_{I'_t}$.

Consider a second policy that uses the same loss matrix, the same variables $\xi_t$, and the same random draws for selecting $I'_t$. When $\xi_t=1$ holds, it selects $I'_t$ and uses the observed loss in the update. When $\xi_t=0$ holds, it selects the smallest index attaining the maximum defining $d_t$, ignores the observation, and uses $(I'_t,0)$ in the update. Since the distribution of the loss matrix and the assignment of gap parameters are fixed, this choice is a function of $H'_{t-1}$, which agrees for both policies by induction. Both policies have the same best fixed arm $i^*$ because the losses are oblivious.

We now apply the self-bounding constraint to the second policy. Since $\xi_t$ is independent of $H'_{t-1}$, $I'_t$, and $\ell_t$, the rounds with $\xi_t=1$ and those with $\xi_t=0$ contribute $q(N-R)$ and $(1-q)\Gamma$, respectively, to the expected sum of the gap parameters of the arms selected by the second policy minus its pseudo-regret. The constraint therefore gives
\begin{equation}
 q(N-R)+(1-q)\Gamma\le C,\qquad
 \Gamma\le \frac{C+qR}{1-q}.
 \label{eq:mask-witness}
\end{equation}
The second inequality follows from $N\ge0$.

Lemma~\ref{lem:signed-gap} gives $qR\le c_1\log(eT)+c_2\sqrt\Gamma$. Let $a=c_2/\sqrt{1-q}$. For $R>0$, combining \eqref{eq:mask-witness} with $\sqrt{C+qR}\le\sqrt C+\sqrt{qR}$ and $a\sqrt{qR}\le qR/2+a^2/2$ gives
\begin{equation}
 R\le\frac{2c_1\log(eT)+2a\sqrt C+a^2}{q}.
 \label{eq:mask-transfer}
\end{equation}
The upper bound in \eqref{eq:mask-transfer} is nonnegative, so it also applies for $R\le0$. For fixed $K$, $\bm{\Delta}$, and $q$, it bounds $R$ from above by a constant times $S\log(eT)+\sqrt{SC}$. For $C\ge T\Delta_{\min}$, the regret bound in the adversarial regime suffices since $\sqrt{SC}\ge\sqrt{TS\Delta_{\min}}$ holds.

\paragraph{The lower bound.}
For every $C\ge0$, the $K$ environments in the stochastic regime used in Appendix~\ref{app:all-slack} are oblivious and give an $\Omega(S\log T)$ lower bound for all policies.

Let $\Delta_{\max}=\max_i\Delta_i$ and $n=\min\{T,\lfloor C/\Delta_{\max}\rfloor\}$. Suppose first that $n\ge\max\{2,K/(64\Delta_{\min}^2)\}$, and set $\varepsilon=\sqrt{K/n}/8\le\Delta_{\min}$. As in \citet[Appendix~A.4]{Ito2021onoptimal}, the gaps are smaller than their gap parameters only in an initial interval of rounds. For each $j$, assign zero to arm $j$ and draw independent Bernoulli losses with means $1/2-\varepsilon$ at $j$ and $1/2$ elsewhere for the first $n$ rounds. Thereafter arm $j$ has mean $1/2$ and each other arm has mean $1/2$ plus its gap parameter. Arm $j$ is optimal in every round. Proposition~\ref{prop:oblivious-slack} gives the smallest corruption level $n(\Delta_{\max}-\varepsilon)\le C$ for this assignment.

Fix any policy. Denote the law of its observed history through round $n$ by $P$ when all means are $1/2$, and by $Q_j$ on the environment with optimal arm $j$. Choose $j$ with $\E_P[N_j(n)]\le n/K$. The calculation of Appendix~\ref{app:likelihood} for $n$ rounds gives $\KL(P,Q_j)=d\,\E_P[N_j(n)]$, where $d=-\log(1-4\varepsilon^2)/2\le 4\varepsilon^2$ since $\varepsilon\le1/4$ holds. Applying Pinsker's inequality to $N_j(n)/n\in[0,1]$ gives
\begin{equation}
 \frac{\E_{Q_j}[N_j(n)]}{n}
 \le \frac1K+\sqrt{\frac{dn}{2K}}
 \le \frac12+\frac{\sqrt2}{8}<\frac34 .
\end{equation}
Hence the expected regret through round $n$ is at least $\varepsilon n/4=\sqrt{Kn}/32$. All later conditional gaps are nonnegative. Since $n\ge2$ holds, we have $n\ge\min\{T,C/(2\Delta_{\max})\}$. Thus $\sqrt{Kn}/32$ is at least $\min\{1,\sqrt{K/(2S\Delta_{\max})}\}\min\{\sqrt{KT},\sqrt{CS}\}/32$. The choice of $j$ may depend on the policy, as allowed in the minimax lower bound.

For all sufficiently large $T$, if $n<\max\{2,K/(64\Delta_{\min}^2)\}$ holds, then $C$ is at most a constant depending only on $K$ and the vector of gap parameters. In this case $\sqrt{CS}=O(S\log T)$. In the remaining cases, the larger of the two lower bounds is at least a fixed multiple of $\min\{\sqrt{KT},S\log T+\sqrt{CS}\}$. The constants and the threshold on $T$ are independent of $C$.
\end{proof}

\section{Additional Results for Section~\ref{sec:upper}}
\label{app:oblivious}

We determine the minimax regret over two smaller classes of environments. In the first, the loss vectors are independent across rounds, and in the second, the same arm is conditionally optimal in every round.

\subsection{Loss Vectors Independent across Rounds}
\label{app:independent}

\begin{proposition}[Loss vectors independent across rounds]
\label{prop:ind-all}
Fix $K\ge2$ and a vector of gap parameters as in Corollary~\ref{cor:all-slack}. Consider the oblivious environments in $\calS_{K,T}(\bm{\Delta},C)$ whose loss vectors are independent across rounds. As $T\to\infty$, the minimax regret over all policies on this class is
\begin{equation*}
\Theta\p{\min\{\sqrt{KT},S\log T+\sqrt{CS}\}}
\end{equation*}
uniformly over $C\ge0$, and Tsallis-INF with RV estimators attains it. The same holds if we also require that the same arm have the smallest mean loss in every round. The constants and the threshold on $T$ may depend on $K$ and $\bm{\Delta}$.
\end{proposition}

\begin{proof}
In the environments used for the lower bound in the proof of Theorem~\ref{thm:oblivious-rate}, the loss vectors are independent across rounds and the same arm has the smallest mean loss in every round. These environments therefore give the lower bound for both classes. It remains to prove the upper bound for the larger class. By \eqref{eq:known-adversarial}, the regret of Tsallis-INF with RV estimators is $O(\sqrt{KT})$.

Suppose $C<T\Delta_{\min}$ holds. Proposition~\ref{prop:oblivious-slack} shows that $i^*$ is the unique best fixed arm and gives $C_\mu\le C$. Since the loss vectors are independent across rounds, $\ell_t$ is independent of $H'_{t-1}$, and the conditional gaps in \eqref{eq:signed-gap-notation} with $q=1$ are $g_{t,i}=\mu_{t,i}-\mu_{t,i^*}$. Hence, we have $\Gamma=C_\mu\le C$, and Lemma~\ref{lem:signed-gap} with $q=1$ gives $R_T\le c_1\log(eT)+c_2\sqrt C$. For the fixed parameters, this bound is $O(S\log T+\sqrt{CS})$. If $C\ge T\Delta_{\min}$ holds, then we have $\sqrt{CS}\ge\sqrt{T\Delta_{\min}S}$, so the bound $O(\sqrt{KT})$ has the claimed order.
\end{proof}

\subsection{The Same Conditionally Optimal Arm in Every Round}
\label{app:conditional-best}

\begin{corollary}[Same conditionally optimal arm in every round]
\label{cor:conditional-best}
Under the assumptions of Theorem~\ref{thm:oblivious-rate}, consider only environments in which the arm with zero gap parameter is conditionally optimal in every round under every policy. The minimax rates in \eqref{eq:all-slack} and \eqref{eq:obl-all} continue to hold for adaptive and oblivious losses, respectively, uniformly over $C\ge0$.
\end{corollary}

\begin{proof}
The upper bounds continue to hold because restricting the class of environments does not increase the minimax regret. For the lower bounds, the arm with zero gap parameter is conditionally optimal in every round in each environment used in Appendix~\ref{app:all-slack} for adaptive losses, including the environments of Theorem~\ref{thm:unrestricted}. For oblivious losses, the environments used in the proof of Theorem~\ref{thm:oblivious-rate} have independent loss vectors across rounds, and this arm has the smallest mean loss in every round.
\end{proof}

\section{Proofs for Section~\ref{sec:contextual}}
\label{app:contextual}

We first give a lemma on alternative environments defined by a likelihood ratio, which we also use for Theorem~\ref{thm:pm}. We then prove the lower and upper bounds of Section~\ref{sec:contextual} and combine them to obtain the minimax regret.

\subsection{An Auxiliary Lemma for Theorems~\ref{thm:contextual} and~\ref{thm:pm}}
\label{app:switch}

In Section~\ref{sec:unrestricted}, the gaps equal the gap parameters from the first round in which \eqref{eq:unrestricted-rule} fails. Here, we also reduce the gaps in that round, by the largest amount for which the sum $V_t$ defined below is at most $C$ whichever action is selected.

Fix a policy, and let $P^\circ$ and $Q^\circ$ be the laws of the observed history in two environments in the stochastic regime. If there are contexts, suppose that the conditional distribution of the current context given the observed history and the decision-maker's past random draws depends only on the observed history and is the same in all environments considered here. Suppose also that, for every history, context, and action, the observation takes finitely many values and its conditional distributions in the two environments have the same support. Let $Z_t$ be the likelihood ratio of $Q^\circ$ to $P^\circ$ through round $t$, with $Z_0=1$. The action probabilities and the conditional probabilities of the contexts are the same under both laws, so $Z_t$ is a positive function of the past contexts, actions, and observations that does not depend on the policy. Let $J_t\in\{0,1\}$ be a function of the context and the action in round $t$, and let $\rho,C>0$. Starting from $V_0=0$, define
\begin{equation}
\rho_t=
\begin{cases}
\rho,&\text{if }V_{s-1}+\rho Z_{s-1}\le C\text{ for all }s\le t,\\
(C-V_{t-1})/Z_{t-1},&\text{if the inequality fails for the first time at }s=t,\\
0,&\text{otherwise},
\end{cases}
\qquad
V_t=V_{t-1}+Z_{t-1}\rho_tJ_t.
\label{eq:switch}
\end{equation}
Let $\tau$ be the first round $t$ in which $V_{t-1}+\rho Z_{t-1}\le C$ fails, with $\tau=\infty$ if there is none. The history before round $t$ determines $\rho_t$ and whether $\tau=t$. By induction, we have $0\le\rho_t\le\rho$ and $V_t\le C$ on every history.

\begin{lemma}
\label{lem:switch}
Let $\widetilde{\calE}$ be an environment in which, in every round before $\tau$, the conditional distribution of the observation given the observed history, the current context, and the selected action is the same as under $Q^\circ$. Then, we have
\begin{equation}
\E_{\widetilde{\calE}}\sqb{\sum_{t=1}^T\rho_tJ_t}=\E_{P^\circ}[V_T]\le C,
\qquad
\E_{P^\circ}[V_T]\ge C\,P^\circ(\tau\le T)-\rho.
\label{eq:switch-budget}
\end{equation}
For every stopping time $\sigma\le T$ and every $\lambda>0$, we also have
\begin{equation}
P^\circ\p{\min_{t\le\sigma}Z_t<e^{-\lambda}}
\le\frac{\KL(P_\sigma^\circ,Q_\sigma^\circ)+\log2}{\lambda},
\label{eq:switch-lr}
\end{equation}
where $P_\sigma^\circ$ and $Q_\sigma^\circ$ are the distributions of the history through round $\sigma$.
\end{lemma}

\begin{proof}
On $\{t\le\tau\}$, the history before round $t$, the context, and the action in round $t$ have the same distribution under $\widetilde{\calE}$ as under $Q^\circ$, and $\rho_t=0$ holds for $t>\tau$. The likelihood ratio through the choice of $I_t$, before the observation in round $t$, is $Z_{t-1}$. Therefore, we have
\begin{equation*}
\E_{\widetilde{\calE}}\sqb{\sum_{t=1}^T\rho_tJ_t}
=\E_{Q^\circ}\sqb{\sum_{t=1}^T\rho_tJ_t}
=\E_{P^\circ}\sqb{\sum_{t=1}^TZ_{t-1}\rho_tJ_t}
=\E_{P^\circ}[V_T]\le C.
\end{equation*}
If $\tau\le T$ holds, then we have $V_T\ge V_{\tau-1}>C-\rho Z_{\tau-1}$. Since the history before round $t$ determines whether $\tau=t$, we have $\E_{P^\circ}[Z_{\tau-1}\mathbbm{1}\sqb{\tau\le T}]=Q^\circ(\tau\le T)\le1$. Taking expectations and using $V_T\ge0$ gives the second inequality of \eqref{eq:switch-budget}.

Let $B$ be the event in \eqref{eq:switch-lr}. Decomposing $B$ according to the first time at which $Z_t<e^{-\lambda}$ holds gives $Q^\circ(B)\le e^{-\lambda}P^\circ(B)\le e^{-\lambda}$. The history through round $\sigma$ determines whether $B$ occurs, so the data processing inequality gives $\KL(P_\sigma^\circ,Q_\sigma^\circ)\ge\lambda P^\circ(B)-\log2$.
\end{proof}

\subsection{Proof of Theorem~\ref{thm:contextual}}
\label{app:contextual-proof}

\begin{proof}
All histories in this proof include the observed contexts. Let $\varepsilon=\sqrt{dmL/n}/9$ and $\rho=\Delta-\varepsilon$. The conditions \eqref{eq:ctx-conditions} give $\varepsilon\le8\Delta/9$, $\rho\ge\Delta/9$, and $n\ge4$.

\paragraph{The environments.}
Let $M_t=\sum_{s=1}^t\mathbbm{1}\sqb{I_s\ne1}$ and use the functions in \eqref{eq:potential}. At each round, $\calE_0$ generates independent Bernoulli losses with mean $1/2$ for action $1$ and mean $1/2+g(M_{t-1})$ for every other action. Since the mapping $f^*(x)=1$ is conditionally optimal at every context, we have
\begin{equation}
R_T^{\mathrm{ctx}}(\pi,\calE_0)=\Delta\E[M_T]-\E[u(M_T)]\ge\varepsilon\E[M_T].
\label{eq:ctx-identity-app}
\end{equation}
Since $u\le C$ holds, this establishes \eqref{eq:ctx-sb} for every policy.

Fix a policy, and let $P^\circ$ be the law of the observed history when, at every context, independent Bernoulli losses have mean $1/2$ for action $1$ and $1/2+\varepsilon$ for the other actions. For $x\in\{1,\ldots,d\}$ and $j\in\{2,\ldots,K\}$, let $Q_{x,j}^\circ$ be the law when only the mean of action $j$ at context $x$ changes to $1/2-\varepsilon$. Let $f_{x,j}$ be the mapping with $f_{x,j}(x)=j$ and $f_{x,j}(z)=1$ for $z\ne x$. We apply the construction of Appendix~\ref{app:switch} to $P^\circ$ and $Q_{x,j}^\circ$ with $J_t=\mathbbm{1}\sqb{I_t\ne f_{x,j}(X_t)}$. The environment $\widetilde{\calE}_{x,j}$ draws losses as under $Q_{x,j}^\circ$ before round $\tau$. From round $\tau$ onward, it draws independent Bernoulli losses with mean
\begin{equation*}
\frac12+(\Delta-\rho_t)\mathbbm{1}\sqb{i\ne f_{x,j}(X_t)}
\end{equation*}
for action $i$. In every round, the conditional gap of each action other than $f_{x,j}(X_t)$ is at least $\Delta-\rho_t\ge\varepsilon$, so $f_{x,j}$ is conditionally optimal throughout. Lemma~\ref{lem:switch} therefore gives
\begin{equation}
\begin{aligned}
R_T^{\mathrm{ctx}}(\pi,\widetilde{\calE}_{x,j})
&\ge\Delta\E_{\widetilde{\calE}_{x,j}}\sqb{\sum_{t=1}^TJ_t}-C,\\
R_T^{\mathrm{ctx}}(\pi,\widetilde{\calE}_{x,j})
&\ge\varepsilon\E_{\widetilde{\calE}_{x,j}}\sqb{\sum_{t=1}^TJ_t}
\ge\frac\varepsilon\rho\E_{P^\circ}[V_T].
\end{aligned}
\label{eq:ctx-pay}
\end{equation}
The first inequality holds for every policy, so $\widetilde{\calE}_{x,j}$ belongs to $\calS^{\mathrm{ctx}}_{d,K,T}(\Delta,C)$. None of the $1+d(K-1)$ environments depends on the policy.

\paragraph{Relative entropy at the stopping time.}
Let $\sigma=\min\{T,\inf\{t:M_t=n\}\}$ and $A=\{M_T<n\}=\{M_\sigma<n\}$. The condition $n\Delta\le C$ implies $g(s)=\varepsilon$ for $s<n$, so the law of the history through round $\sigma$ in $\calE_0$ is that under $P^\circ$. If $\E_{P^\circ}[M_\sigma]\ge9n/32$ holds, then \eqref{eq:ctx-identity-app} gives $R_T^{\mathrm{ctx}}(\pi,\calE_0)\ge9\varepsilon n/32=\sqrt{dmnL}/32$.

Suppose instead that $\E_{P^\circ}[M_\sigma]<9n/32$, which implies $P^\circ(A^c)<9/32$. Given the past, the current context, and the selected action, the conditional distribution of the observed loss differs between $P^\circ$ and $Q_{x,j}^\circ$ only for action $j$ at context $x$. The calculation of Appendix~\ref{app:likelihood} and $d_\varepsilon\le16\varepsilon^2$ give
\begin{equation}
\frac1{dm}\sum_{x=1}^d\sum_{j=2}^K\KL(P_\sigma^\circ,Q_{x,j,\sigma}^\circ)
=\frac{d_\varepsilon}{dm}\E_{P^\circ}[M_\sigma]
\le\frac{16\varepsilon^2}{dm}\cdot\frac{9n}{32}=\frac L{18}.
\label{eq:ctx-sum-kl-app}
\end{equation}
Fix a pair $(x,j)$ whose relative entropy is at most $L/18$, and let $B$ be the event that the likelihood ratio $Z_t$ of $Q_{x,j}^\circ$ to $P^\circ$ satisfies $Z_t<e^{-3L/4}$ for some $t\le\sigma$. By \eqref{eq:switch-lr} and $L\ge16$, we have
\begin{equation*}
P^\circ(B)\le\frac43\p{\frac1{18}+\frac{\log2}{L}}<\frac5{32}.
\end{equation*}

\paragraph{The number of occurrences of a context.}
Let $U_x$ be the number of occurrences of context $x$, and let $G_x=\{U_x\ge T/(2d)\}$. In the deterministic sequence, $G_x$ always occurs. When contexts are drawn independently and uniformly, $U_x$ is binomial with mean $T/d$ under every environment and policy. Applying Markov's inequality to $2^{-U_x}$ gives
\begin{equation}
\Pr(G_x^c)
\le\exp\p{\frac{T\log2}{2d}}\p{1-\frac1{2d}}^T
\le\exp\p{-\frac{T(1-\log2)}{2d}}
\le\exp\p{-\frac{T}{8d}}.
\label{eq:iid-tail}
\end{equation}
The last step uses $\log2<3/4$. Since $T/d\ge ne^{16}$ holds by \eqref{eq:ctx-conditions}, this probability is less than $1/32$. In both cases, we obtain $P^\circ(A\cap G_x\setminus B)>17/32$.

\paragraph{A lower bound on $\E_{P^\circ}[V_T]$.}
On $A$, we have $\sigma=T$, and action $j$ is selected fewer than $n$ times. If $\tau>T$ held on $A\cap G_x\setminus B$, the selections of actions other than $j$ at context $x$ would give
\begin{equation*}
V_T\ge\rho e^{-3L/4}\p{\frac T{2d}-n}
\ge\frac{n\Delta}9\p{\frac{e^{L/4}}{2d}-e^{-3L/4}}>\frac{3n\Delta}2>C,
\end{equation*}
where we use $e^{L/4}\ge e^4d$ and $C<(n+1)\Delta$. This contradicts $V_T\le C$. Hence $P^\circ(\tau\le T)>17/32$, and \eqref{eq:switch-budget} gives $\E_{P^\circ}[V_T]\ge17C/32-\rho\ge9C/32$, where we use $C\ge n\Delta\ge4\rho$. By \eqref{eq:ctx-pay} and $C\ge n\rho$, the regret on $\widetilde{\calE}_{x,j}$ is at least $9\varepsilon n/32=\sqrt{dmnL}/32$. Equation~\eqref{eq:floor} proves the second inequality of \eqref{eq:ctx-lower}.

\paragraph{The smallest corruption levels.}
We have $C<3n\Delta/2\le\rho T$. In every environment above, each action other than the conditionally optimal one has a positive conditional gap, so the mapping attaining the minimum in \eqref{eq:ctx-regret} is unique. On $\calE_0$, always selecting action $2$ makes the regret in \eqref{eq:ctx-identity-app} equal to $\Delta T-C$. On $\widetilde{\calE}_{x,j}$, consider the policy that selects action $1$ at context $x$ and action $2$ at every other context. It never selects action $j$ at context $x$, so $Z_t=1$ and $J_t=1$ hold in every round, and the conditional gap of the selected action is $\Delta-\rho_t$. Since $\rho T\ge C$ holds, the reductions $\rho_t$ sum to $C$, and the regret is $\Delta T-C$. Hence, the smallest corruption level of each environment is $C$.
\end{proof}

\subsection{Proof of Proposition~\ref{prop:ctx-upper}}
\label{app:ctx-upper}

The learning rate at each context depends on the number of occurrences of that context. To apply the self-bounding constraint with a single corruption level $C$, we sum the regret bounds for all contexts before using the constraint.
\begin{proof}
Condition on the entire context sequence $Z$. Let $U_x$ be the number of occurrences of context $x$ and $t_{x,k}$ the round of its $k$th occurrence. Conditional on $Z$, these rounds are fixed. For each context $x$, run a separate copy of Tsallis-INF with RV estimators and learning rate $4/\sqrt{k}$ at the $k$th occurrence of $x$. Relabel actions at each context so that action $f^*(x)$ has label $1$. Let $p^Z_{x,k,j}=\Pr(I_{t_{x,k}}=j\mid Z)$ under this labeling. For $U_x>0$, the expected regret relative to $f^*(x)$ at this context is at most
\begin{equation}
a\sum_{k=1}^{U_x}\sum_{j=2}^K\sqrt{p^Z_{x,k,j}/k}+D_{U_x},
\qquad
D_v=14K\log v+3\sqrt K/4+15.
\label{eq:ctx-generic-upper}
\end{equation}
This follows from \citet[equation (12)]{Masoudian2021} applied to the successive occurrences of context $x$, using $p\le\sqrt p$ for $p\in[0,1]$. The stability and penalty bounds in that analysis hold for regret relative to any fixed action. Losses may depend on past interactions at other contexts. Conditional on $Z$ and the past, the decision-maker's current draw is still independent of the current loss vector, as required for the loss estimate at this context.

A context that does not occur contributes zero regret. The sum of the terms $D_{U_x}$ over $x$ with $U_x>0$ is at most $dJ_H/2$. If each context occurs exactly $H$ times, then $U_x=H$ holds for all $x$. In general, $\sum_{x:U_x>0}\log U_x\le\sum_x\log(1+U_x)\le d\log(1+T/d)$ by concavity.

Arrange the $T$ pairs $(x,k)$ with $1\le k\le U_x$ in increasing order of $k$, breaking ties by context index. Denote the $s$th pair by $(x_s,k_s)$ and set $p^Z_{s,j}=p^Z_{x_s,k_s,j}$. Since at most $d$ pairs have the same $k$, we have $s\le dk_s$. Taking the sum of \eqref{eq:ctx-generic-upper} over contexts and then expectation over $Z$, and using concavity of the square root, gives
\begin{equation}
R_T^{\mathrm{ctx}}\le a\sqrt d\sum_{s=1}^{T}\sum_{j=2}^K\sqrt{\frac{p_{s,j}}s}+\frac{dJ_H}{2},
\qquad
p_{s,j}=\E[p^Z_{s,j}].
\label{eq:ctx-averaged-upper}
\end{equation}
Here $f^*$ attains the minimum in \eqref{eq:ctx-regret}, where the expectations are not conditioned on $Z$, so the expected sum over contexts of the regrets relative to $f^*(x)$ is $R_T^{\mathrm{ctx}}$. Each $p_s$ is a probability vector. The ordering does not change the number of selections other than $f^*(X_t)$, so \eqref{eq:ctx-sb} is
\begin{equation}
R_T^{\mathrm{ctx}}\ge \Delta\sum_{s=1}^T\sum_{j=2}^K p_{s,j}-C .
\label{eq:ctx-averaged-sb}
\end{equation}
The proof of \citet[Theorem~4]{Masoudian2021} derives its bound only from two inequalities of the forms \eqref{eq:ctx-averaged-upper} and \eqref{eq:ctx-averaged-sb} and the fact that each $p_s$ is a probability vector. We apply it with $T$ rounds, coefficient $a\sqrt d$, and corruption level $C$. Its equation (11) gives \eqref{eq:ctx-upper} under \eqref{eq:ctx-upper-range}, since $T(K-1)/(CS)=T\Delta/C$ holds.

For the adversarial regime, fix a mapping $f$ attaining the minimum in \eqref{eq:ctx-regret}. Conditional on $Z$, \citet[Theorem~1]{Zimmert2021tsallisinf} bounds the expected regret relative to $f(x)$ at each context $x$ that occurs. Summing over these contexts and taking the expectation over $Z$ gives the upper bound $2\sqrt{K}\E\sqb{\sum_x\sqrt{U_x}}+d(10K\lambda_H+16)$. The inequality $\sum_x\sqrt{U_x}\le\sqrt{dT}$ gives the stated regret bound in the adversarial regime.
\end{proof}

\subsection{Matching Bounds for a Fixed Number of Rounds}
\label{app:ctx-matching}

Let $D_{\mathrm{ctx}}=\sqrt{dCSh}$. For either distribution of the context sequence, assume the conditions of Theorem~\ref{thm:contextual} and Proposition~\ref{prop:ctx-upper} and $dJ_H\le D_{\mathrm{ctx}}$. Then, we have
\begin{equation}
\frac1{32\sqrt2}D_{\mathrm{ctx}}\le\calR^{\mathrm{ctx}}\le12D_{\mathrm{ctx}} .
\label{eq:ctx-minimax-app}
\end{equation}
The lower bound is Theorem~\ref{thm:contextual}, whose conditions imply $h>1$, since $C/\Delta<n+1\le3n/2$ and $L=\log(T/n)\ge16$ hold. For the upper bound, let $H_0=\log(H\Delta^2/(a^2(K-1)))$. Proposition~\ref{prop:ctx-upper} assumes $H_0\ge0$, and \eqref{eq:ctx-upper-range} gives $C/(a^2dS)\ge H_0+1\ge1$. Thus, we have $h=H_0-\log(C/(a^2dS))\le H_0$, and hence $a dSh\le D_{\mathrm{ctx}}$ holds. The first two terms of \eqref{eq:ctx-upper} are at most $3aD_{\mathrm{ctx}}$ and $5aD_{\mathrm{ctx}}$, respectively. Adding $dJ_H$ gives at most $(8a+1)D_{\mathrm{ctx}}\le12D_{\mathrm{ctx}}$.

\subsection{Proof of Corollary~\ref{cor:ctx-all-slack}}
\label{app:ctx-all-slack}

\begin{proof}
Fix any policy and either distribution of the context sequence. Consider the environment in the stochastic regime with independent Bernoulli losses of mean $1/2$ at action $1$ and $1/2+\Delta$ at every other action in every context. It satisfies the self-bounding constraint with $C=0$. Let $P$ be the law of the observed history on this environment, and let $Q_{x,j}$ be the law under the alternative environment that changes only the mean of action $j>1$ at context $x$, to $1/2-\Delta$. This alternative also satisfies the constraint with $C=0$. Let $U_x$ be the number of occurrences of context $x$, $N_{x,j}$ the number of selections of action $j$ at context $x$, and $B=\sqrt{dKT}$. If the regret of the policy on any of these $1+d(K-1)$ environments exceeds $B$, this regret is $\Omega(dS\log T)$ for large $T$. Otherwise, we have $\Delta\E_P[N_{x,j}]\le B$ and $\Delta\E_{Q_{x,j}}[U_x-N_{x,j}]\le B$. For $A_{x,j}=\{N_{x,j}\le T/(4d)\}$ these bounds give
\begin{equation}
P(A_{x,j})\ge1-\frac{4dB}{\Delta T},\qquad
Q_{x,j}(A_{x,j})\le\frac{4dB}{\Delta T}+\delta_T ,
\end{equation}
where $\delta_T=0$ for the deterministic sequence and $\delta_T=\exp(-T/(8d))$ when contexts are drawn independently and uniformly. Indeed, on $A_{x,j}\cap\{U_x\ge T/(2d)\}$ the policy selects an action other than $j$ at context $x$ at least $T/(4d)$ times. When contexts are random, \eqref{eq:iid-tail} bounds $\Pr(U_x<T/(2d))$ under either environment because both give $U_x$ the same distribution.

The relative entropy between the joint distributions of the contexts, actions, and observed losses over $T$ rounds is $d_\Delta\E_P[N_{x,j}]$, by the calculation of Appendix~\ref{app:likelihood}, since both environments have the same distribution of contexts. Applying the data processing inequality to $\mathbbm{1}\sqb{A_{x,j}}$ gives $d_\Delta\E_P[N_{x,j}]\ge(1/2-o(1))\log T$, uniformly over the policies and the finitely many pairs $(x,j)$. Since $d_\Delta\le16\Delta^2$ holds, the regret $\Delta\sum_x\sum_{j>1}\E_P[N_{x,j}]$ on the first environment is $\Omega(dS\log T)$. This lower bound holds for every $C\ge0$.

Fix $c_1>\max\{a^2dS,dS/32,(28dK)^2/(dS)\}$ and $0<c<\exp(-16-4\log d)$. For $0\le C\le c_1\log T$, equation (10) of \citet[Theorem~4]{Masoudian2021}, applied to \eqref{eq:ctx-averaged-upper} and \eqref{eq:ctx-averaged-sb}, gives an upper bound of order $\log T$. Indeed, the bound is $a^2dS(\log(T(K-1)/S^2)+3-2\log(a\sqrt d))+C+dJ_H$. On this interval $C\log_+(T\Delta/C)$ is increasing and is $O((\log T)^2)$ at $C=c_1\log T$, so \eqref{eq:ctx-matching} holds there, including $C=0$ by the stated convention.

On $c_1\log T\le C\le cT\Delta$, both $h$ and $L$ exceed $16+4\log d$ and $L\le\log T$ for all sufficiently large $T$. We have $n\ge C/(2\Delta)\ge d(K-1)L/(64\Delta^2)$. The lower bound on $C$ in \eqref{eq:ctx-upper-range} is $a^2dS(\log T+O(1))$. Also, $D_{\mathrm{ctx}}$ is increasing on this interval, and we have $D_{\mathrm{ctx}}(c_1\log T)/\log T\to\sqrt{dc_1S}>28dK$. Thus all conditions of \eqref{eq:ctx-minimax-app} hold uniformly on the interval for large $T$. On this interval, we have $dS\log T=O(D_{\mathrm{ctx}})$ and $D_{\mathrm{ctx}}^2=d(K-1)Th e^{-h}\le dKT/e$. This proves \eqref{eq:ctx-matching} for $c_1\log T\le C\le cT\Delta$.

Finally, for $C\ge cT\Delta$ the class at $C$ includes the class at $cT\Delta$, where \eqref{eq:ctx-minimax-app} gives a lower bound of order $\sqrt{dKT}$ for the fixed parameters. The regret bound in the adversarial regime in Proposition~\ref{prop:ctx-upper} gives the upper bound. Since $dCS\log_+(T\Delta/C)\ge cd(K-1)T$ holds for these $C$, the right-hand side of \eqref{eq:ctx-matching} also has order $\sqrt{dKT}$. The same policy and thresholds on $T$ work uniformly in $C$.
\end{proof}

\section{Proofs for Section~\ref{sec:partial-monitoring}}
\label{app:pm-details}

We classify the game of Section~\ref{sec:hard-game}, complete the proof of Theorem~\ref{thm:pm}, and prove the upper bound and the minimax rate of Section~\ref{sec:pm-upper}.

\subsection{Observability of the Game}
\label{app:pm-cells}

The cell of an action is the set of outcome distributions under which it minimizes expected loss. In \eqref{eq:hard-game}, the probability $p$ of outcome $1$ determines the expected loss vector $(1/2,p,1)$. The cells of actions $1$ and $2$ are $[1/2,1]$ and $[0,1/2]$. They have full dimension and share the boundary point $p=1/2$, so these actions are neighbors. Action $3$ has an empty cell because action $1$ strictly dominates it. The game is non-degenerate and has no identical rows in its loss matrix.

The signal matrix of an action has one row per feedback symbol, indicating which outcomes produce that symbol. Only the cells of actions $1$ and $2$ contain their common boundary, and both signal matrices consist of the row $(1,1)$. The loss difference $\mathsf L_2-\mathsf L_1=(-1/2,1/2)$ lies outside its span, so this neighboring pair is not locally observable. The signal matrix of action $3$ is the $2\times2$ identity, whose rows span the loss difference. Equivalently, the observation function $w$ defined by $w(3,y)=y-1/2$ and $w(1,\star)=w(2,\star)=0$ satisfies
\begin{equation}
\sum_{a=1}^3w(a,\Phi_{a,y})=\mathsf L_{2,y}-\mathsf L_{1,y}.
\label{eq:pm-observability}
\end{equation}
Hence the game is globally observable, and it is a hard game in the classification of \citet{lattimore2020bandit}.

In contrast, the binary bandit game of Section~\ref{sec:partial-monitoring} is locally observable, since the loss difference of any actions $i$ and $j$ is the observation $y_i$ at $i$ minus the observation $y_j$ at $j$. In every environment used to prove Theorem~\ref{thm:unrestricted}, the conditional law of each outcome vector given the past is a product of Bernoulli distributions. Thus that theorem holds for this game.

\subsection{Constants and the Smallest Corruption Level in the Proof of Theorem~\ref{thm:pm}}
\label{app:pm-constants}

Recall that $\varepsilon=(L/n)^{1/3}/6$ and $\rho=\Delta-\varepsilon$. The condition $n\ge L/(64\Delta^3)$ gives $\varepsilon^3=L/(216n)\le8\Delta^3/27$, so we have $\varepsilon\le2\Delta/3$ and $\rho\ge\Delta/3$. Since $L\ge24$ and $\Delta\le1/4$ hold, it also gives $n\ge24$.

The inequalities $n\ge C/(2\Delta)$ and $\log(T/n)\ge\log(T\Delta/C)>0$ imply
\begin{equation}
n^{2/3}L^{1/3}
\ge\frac1{2^{2/3}}\p{\frac{C^2}{\Delta^2}\log(T\Delta/C)}^{1/3}.
\label{eq:pm-floor}
\end{equation}
Finally, $C<\Delta(n+1)\le3\Delta n/2$ and $T/n\ge e^{24}$ imply $C\le\rho T$. On $\calE_0$, the policy that always selects action $2$ has $N_2(T)=T$ and $N_3(T)=0$, so \eqref{eq:pm-identity} equals $\Delta T-C$. On $\widetilde{\calE}$, the policy that always selects action $1$ never observes the outcome, so $Z_t=1$ and $J_t=1$ hold in every round. The conditional gap of action $1$ is $\Delta-\rho_t$. Since $\rho T\ge C$ holds, the reductions $\rho_t$ sum to $C$, and the regret is $\Delta T-C$. Therefore, the smallest corruption level of each environment is $C$.

\subsection{Reduction to Bandits with a Weakly Observable Graph}
\label{app:graph}

For any nonanticipating environment in the game \eqref{eq:hard-game}, assign losses $\ell_t=(1/2,Y_t,1)$ to the vertices of \eqref{eq:weak-graph}. The feedback on this graph is $\{(1,1/2)\}$ after action $1$, the empty set after action $2$, and $\{(1,1/2),(2,Y_t),(3,1)\}$ after action $3$. To run a policy for this graph in the game, give it these observations after each action, inserting the known constants. Conversely, to run a policy for the game on this graph, give it $\star$ after actions $1$ and $2$ and the observed $Y_t$ after action $3$.

With the same random draws for the policy and the outcomes, the actions and losses coincide in every round. The pseudo-regret and the expected number of times each action is selected therefore agree, so the self-bounding constraint holds for every policy on the graph whenever it holds for every policy in the game. In particular, the two environments \eqref{eq:pm-target} and \eqref{eq:pm-alternative} have the same smallest corruption levels in both models, and Theorem~\ref{thm:pm} holds for all policies on this graph.

Vertex $2$ has incoming neighborhood $\{3\}$ and no self-loop, while vertex $1$ does not reveal it. Vertices $1$ and $3$ do have self-loops. Hence the graph is observable but not strongly observable. Its only weakly observable vertex is $2$, which is observed from the singleton set $\{3\}$, so the weak domination number is $1$. The fractional domination number is also $1$: the constraint for vertex $2$ requires weight at least $1$ on vertex $3$, and placing weight $1$ on vertex $3$ covers all three vertices.

By this correspondence between the game and the graph, the rate in \eqref{eq:pm-matching} also holds for the minimax regret of bandits with this graph over the loss vectors $(1/2,Y_t,1)$ generated by environments in $\calS_G(T,\Delta,C)$.

\subsection{Proof of the Upper Bound \eqref{eq:pm-upper}}
\label{app:pm-upper}

For any environment in $\calS_G(T,\Delta,C)$, the assignment of losses in Appendix~\ref{app:graph} preserves the self-bounding constraint and the unique best fixed action for every policy on the graph \eqref{eq:weak-graph}. We can therefore apply the regret bound for bandits with graph feedback to the game.

The graph has three vertices and fractional domination number $1$, and the minimum positive gap parameter is $\Delta$ whether action $1$ or action $2$ is optimal. For this graph, \citet[Corollary 11]{Tsuchiya2024asimple} requires $T\ge\max\{(\log 3)^2,\Delta^{-3}+C/\Delta\}$. Since $\Delta\le1/4$ holds, the condition reduces to $T\ge\Delta^{-3}+C/\Delta$. The additive term $\kappa'$ in that corollary is $O(1+(\Delta^{-3}+C/\Delta)^{2/3})$, which gives \eqref{eq:pm-upper} with a constant depending only on the graph. Their definition of observability excludes self-loops, but the proof of their Theorem~10 uses only that forced exploration observes every vertex. Here, selecting action $3$ reveals the losses of all three vertices.

\subsection{Proof of Corollary~\ref{cor:pm-all-slack}}
\label{app:pm-all-slack}

\begin{proof}
For a lower bound valid at every $C$, let $P$ and $Q$ be the laws of the observed history of a given policy when the outcomes are independent draws from $\operatorname{Ber}(1/2+\Delta)$ and $\operatorname{Ber}(1/2-\Delta)$, respectively. In the first environment, actions $2$ and $3$ have gaps $\Delta$ and $1/2$ relative to action $1$. In the second, actions $1$ and $3$ have gaps $\Delta$ and $1/2+\Delta$ relative to action $2$. Both environments therefore belong to $\calS_G(T,\Delta,0)$. If the regret of the policy on either environment exceeds $T^{2/3}$, this regret is $\Omega(\Delta^{-2}\log T)$ for large $T$. Otherwise, for $A=\{N_2(T)\le T/2\}$ we have $P(A)\ge1-2/(\Delta T^{1/3})$ and $Q(A)\le2/(\Delta T^{1/3})$. Since only action $3$ reveals the outcome, the calculation of Appendix~\ref{app:likelihood} for $T$ rounds and the data processing inequality applied to $\mathbbm{1}\sqb{A}$ give
\begin{align*}
d_\Delta\E_P[N_3(T)]
&\ge P(A)\log(1/Q(A))-\log2\\
&\ge(1/3-o(1))\log T,
\end{align*}
where the $o(1)$ term is uniform over the policies. Each selection of action $3$ incurs regret $1/2$ in the first environment, and $d_\Delta\le16\Delta^2$ holds by \eqref{eq:d}. The regret in this environment is therefore $\Omega(\Delta^{-2}\log T)$.

Let $D_G(C)=(C^2\Delta^{-2}\log(T\Delta/C))^{1/3}$ and $c_1=1/(32\Delta^2)$, and choose $0<c<e^{-24}$. For $C\le cT\Delta$, the condition $T\ge\Delta^{-3}+C/\Delta$ of \eqref{eq:pm-upper} holds for all sufficiently large $T$. For $0\le C\le c_1\log T$, the environment class is contained in the class at $c_1\log T$, where \eqref{eq:pm-upper} is $O(\log T)$. On this interval $F_T^G(C)$ is of order $\log T$ uniformly, since $C^2\log_+(T\Delta/C)$ increases with $C$ and is $O((\log T)^3)$ at $C=c_1\log T$.

Next suppose $c_1\log T\le C\le cT\Delta$. For all sufficiently large $T$, we have $2\le n<T$, $n\ge C/(2\Delta)\ge\log T/(64\Delta^3)\ge L/(64\Delta^3)$, and $L\ge\log(T\Delta/C)\ge24$, so Theorem~\ref{thm:pm} gives the lower bound $D_G(C)/(16\,2^{2/3})$. Further, $D_G(C)$ is increasing on this interval and has order $\log T$ at $C=c_1\log T$, so $\log T=O(D_G(C))$ holds uniformly. Since $(C/\Delta)^{2/3}\le D_G(C)$ also holds, the right-hand side of \eqref{eq:pm-upper} is $O(D_G(C))$. With $h=\log(T\Delta/C)$, we have $D_G(C)^3=T^2he^{-2h}\le T^2$, so $\min\{T^{2/3},F_T^G(C)\}$ has the same order.

For $C\ge cT\Delta$, the environment class contains the class at $cT\Delta$, where the lower bound has order $T^{2/3}$. Since $F_T^G(C)\ge(cT)^{2/3}$ holds, the $O(T^{2/3})$ bound in the adversarial regime completes the proof. The thresholds on $T$ are independent of $C$.
\end{proof}

\end{document}